\PassOptionsToClass{12pt}{jmlr}
\documentclass{colt2026}
\usepackage{times}
\usepackage{amsmath,amssymb,natbib}
\usepackage{booktabs,array,mathtools,tikz}
\usepackage{hyperref}
\definecolor{lake}{HTML}{116459}
\definecolor{inkblue}{HTML}{21496C}
\definecolor{rust}{HTML}{97422F}

\ifdefined\coltauthor
  \hypersetup{linkcolor=inkblue,citecolor=lake,urlcolor=inkblue,hypertexnames=false,
    pdftitle={When Does Self-Consuming Training Match the Clean PAC Rate?},
    pdfauthor={Shihao Wang and Xueru Zhang}}
  \jmlrvolume{}\jmlryear{}\jmlrpages{}\editor{}
  \jmlrproceedings{}{}
  \makeatletter\renewcommand{\@titlefoot}{}\makeatother
  \jmlrworkshop{Preprint}
  \coltauthor{\Name{Shihao Wang} \Email{wang.17571@osu.edu}\and
  \Name{Xueru Zhang} \Email{zhang.12807@osu.edu}\\
  \addr Department of Computer Science and Engineering, The Ohio State University}
  \title[Self-Consuming Training and the Clean PAC Rate]{When Does Self-Consuming Training \mbox{Match the Clean PAC Rate?}}
  \providecommand{\phantomsection}{}
  \newcommand{\statementlabel}[1]{\phantomsection\label{#1}}
  \newcommand{\releasealgref}{\ref{alg:stages}}
\else
  \usepackage{amsthm}
  \newtheorem{theorem}{Theorem}
  \newtheorem{lemma}[theorem]{Lemma}
  \newtheorem{proposition}[theorem]{Proposition}
  \newtheorem{corollary}[theorem]{Corollary}
  \title{When Does Self-Consuming Training Match the Clean PAC Rate?}
  \author{Shihao Wang\\The Ohio State University\\\texttt{wang.17571@osu.edu}
    \and Xueru Zhang\\The Ohio State University\\\texttt{zhang.12807@osu.edu}}
  \date{}
  \newcommand{\statementlabel}[1]{\label{#1}}
  \newcommand{\releasealgref}{1}
\fi
\newcommand{\eps}{\epsilon}
\newcommand{\opt}{f^\star}
\newcommand{\HH}{\mathcal H}
\newcommand{\EE}{\mathbb E}
\newcommand{\ind}{\mathbf 1}
\newcommand{\kl}{D_{\mathrm{KL}}}
\newcounter{releasealg}
\begin{document}
\maketitle

\begin{abstract}
In self-consuming training, a classifier labels some of its successor's data. We study
realizable binary classification on fresh inputs with hidden label sources. For known,
varying mixing and flip probabilities, we characterize the value of each observation in clean
examples at error $\eps$. Up to constants, the effective sample size for one release
suffices for all later releases. Exact copies preserve the clean PAC rate. At fixed confidence and genuine
share in $(0,1)$, a fixed positive flip rate costs a factor of order $\log(1/\eps)$. It also
changes the consistency criterion for known shares $\rho_i$ from $\sum_i\rho_i=\infty$ to
$\sum_i\rho_i^2=\infty$. No rule with hidden shares works on all decreasing schedules meeting
this last condition.
\end{abstract}

\section{Introduction}\label{sec:intro}

Consider a document archive labeled partly by people and partly by a classifier. Each new
classifier learns from the archive and labels incoming documents. If the sources go
unrecorded, \emph{can we still learn as efficiently as if we could identify the human
labels?}

In our binary model of this self-consuming process, $n$ genuine examples train $f_0$. In
generation $t$, each of $n$ fresh inputs $X_i$ receives a label
\[
 \widetilde Y_i=
 \begin{cases}
 f^\star(X_i) & \text{with probability }\rho,\\
 f_{t-1}(X_i)\oplus F_i & \text{with probability }1-\rho,
 \end{cases}
 \qquad F_i\sim\mathrm{Ber}(q).
\]
Here $f^\star$ is the target and $\rho$ the genuine share. A generated label copies
$f_{t-1}(X_i)$ unless $F_i=1$, when it flips. At $q=1/2$ it is a fair bit. The learner sees
$(X_i,\widetilde Y_i)$ without a source tag and uses the archive to release $f_t$.

At fixed confidence, a realizable class of VC dimension $d$ needs order $d/\eps$ clean
examples in the worst case for error $\eps$ \citep{hanneke}. For exact copies ($q=0$),
\citet{amin} asked whether one rule could attain inverse-linear error at every generation.
\citet[Theorem~1]{iseulaxa} give the minimax expected rate $\Theta(\min\{1,d/[n(1+\rho
t)]\})$ even for unknown fixed $\rho$. The denominator is the expected genuine count.

\emph{Does that count still suffice when the classifier samples labels?} With exact copies a
disagreement $\widetilde Y_i\ne f_{t-1}(X_i)$ certifies a mistake. With flips, its probability
rises from $p=(1-\rho)q$ on a correct prediction to $p+\rho$ on a mistake,
a factor of $e^\ell$, where $\ell=\log(1+\rho/p)$
(infinite if $p=0<\rho$). At fixed confidence and known probabilities we
obtain
\[
 \text{Clean examples per observation at error }\eps
 \ \asymp\ \rho\min\{1,\ell/\log(e/\eps)\}.
\]
\begin{table}[t]
\caption{Sample complexity at $90\%$ confidence. Worst-case orders for fixed $\rho>0$ and $q$, $m_0=d/\eps$, $L_\eps=\log(e/\eps)$ and seed size $n\le c\,m_0$ for small $c$.}\label{tab:compare}
\centering\small\renewcommand{\arraystretch}{1.15}
\begin{tabular*}{\linewidth}{@{\extracolsep{\fill}}lll@{}}
\toprule
Training data & Clean examples per row & Additional observations\\
\midrule
Clean labels & $1$ & $m_0$\\
Mixture with source tags & $\rho$ & $m_0/\rho$\\
\midrule
Untagged, exact copies & $\rho$ & $m_0/\rho$\\
Untagged, random flips & $\rho\min\{1,\ell/L_\eps\}$ & $(m_0/\rho)\max\{1,L_\eps/\ell\}$\\
Untagged, fair bits ($\rho\le1/2$) & $\rho^2/L_\eps$ & $m_0L_\eps/\rho^2$\\
\bottomrule
\end{tabular*}
\par\smallskip
\begin{minipage}{\linewidth}
\footnotesize For exact copies \citet{iseulaxa} give the fixed-share rate in expectation.
Theorem~\ref{thm:adaptive} allows adaptive sources. Theorem~\ref{thm:main} covers disclosed
probabilities throughout, including fair bits ($q=1/2$).
\end{minipage}
\end{table}
Even as $\rho$ and $q$ change, we can add these values, count each seed example as one and
compare the sum with $d/\eps$.

\paragraph{One flip in a thousand.}
Suppose the genuine share in generation $j$ is $1/j$. With $q=1/1000$, at $j=1001$ a
disagreement is twice as likely on a mistake as on a correct prediction. The ratio tends to
one. Each late observation contributes only $O(1/j^2)$ at any fixed accuracy. In fact, the
effective sample size defined in Section~\ref{sec:main} satisfies
\[
 \underbrace{n\Big(1+\sum_{j=1}^t 1/j\Big)}_{\text{expected genuine count}}\longrightarrow\infty
 \qquad\text{while}\qquad
 \underbrace{B_t(\eps)}_{\text{effective sample size}}<17n\quad\text{for all $t,\eps$.}
\]
The worst-case error can therefore stay bounded away from zero (Appendix~\ref{app:noise}).
With $q_j=1/(2j)$ the ratio tends to three. Learning continues, though more slowly than with
exact copies (Table~\ref{tab:outcomes}).

\paragraph{Learning without a target accuracy.}
How should the learner weight today's observations if it does not know the accuracy it will
eventually need? It sets successively finer targets. At each target it either estimates the
gain from changing predictions or searches for the remaining mistakes of the current
classifier (Section~\ref{sec:method}). Once enough data have arrived for a prescribed
accuracy, the guarantee covers every later release. Even a single known deadline requires the
same order of data (Section~\ref{sec:lower}).

\paragraph{Unknown shares.}
A tag identifies the source of one label. The share tells us only how often to expect genuine
labels. With exact copies we can dispense with both. With flips the learner may be unable to
tell which periods carry most of the information (Section~\ref{sec:hidden}).

\paragraph{Related work.}
Studies of self-consuming generators examine collapse \citep{mad,shumailov} and the effects
of retaining or replenishing real data \citep{gerstgrasser,bakshi}. In discrete distribution
estimation, losing tags can reduce a batch's contribution from linear to quadratic in $\rho$
\citep{kanabar}. Here even the relative value of two batches can depend on the target
accuracy.

\section{A sharp sample bound for changing mixtures}\label{sec:main}

Fix a binary class $\HH$ of VC dimension $d\ge1$ and a target $\opt\in\HH$. Inputs are
i.i.d.\ from an unknown law $P$. After the $n\ge1$ genuine seed examples, generation $t$ uses
$g=f_{t-1}$ on rows $(t-1)n<i\le tn$.

Allow the probabilities in Section~\ref{sec:intro} to vary. On row $i$, draw
$A_i\sim\mathrm{Ber}(\rho_i)$ and $F_i\sim\mathrm{Ber}(q_i)$ independently of each other, all
other coins, inputs and learner randomness. Use $\opt(X_i)$ if $A_i=1$ and $g(X_i)\oplus F_i$
otherwise, with $\oplus$ addition modulo two. The learner knows the deterministic
$\rho_i\in[0,1]$, $q_i\in[0,1/2]$ by row $i$ but sees neither bit.

After each batch it may use the full history to retain or replace $g$, possibly outside
$\HH$. We measure $R(f)=P(f\ne\opt)$, assume measurability, allow unrestricted computation
and use natural logs unless specified.

\subsection{What a disagreement reveals}

We seek the error bit $E_i=\ind\{g(X_i)\ne\opt(X_i)\}$ and observe $V_i=\ind\{\widetilde
Y_i\ne g(X_i)\}$. A genuine label reveals the error bit. A synthetic label reveals the flip.
\begin{equation}\label{eq:gap}
 V_i=A_i E_i+(1-A_i)F_i,\qquad
 \Pr(V_i=1\mid X_i,\text{past})=
 \begin{cases}
 p_i=(1-\rho_i)q_i & E_i=0,\\
 u_i=p_i+\rho_i & E_i=1.
 \end{cases}
\end{equation}
At $\rho_i=1\%$, these rates are $9.9\%$ and $10.9\%$ for $q_i=10\%$, versus $0$ and $1\%$
for exact copies. The gaps agree but the likelihood ratios differ. Set
$\ell_i=\log(u_i/p_i)$, infinite if $p_i=0<\rho_i$. Ignore zero-share rows and assign them
zero weight.

\subsection{Why the target accuracy matters}

Suppose $g$ predicts zero on $K$ equally likely points. One uniformly chosen point is
positive. Error below $1/K$ requires locating it. A certified positive settles the question.
A disagreement with $u_i/p_i=3$ only triples the odds for the observed point.

With tags, a row gives at most $\rho_i h(1/K)\le\rho_i\log(eK)/K$ nats, where $h$ is binary
entropy. Without tags, comparing \eqref{eq:gap} to an all-negative target gives a second
bound, $2\rho_i\ell_i/K$ (Section~\ref{sec:lower}). Both bounds apply to untagged data. At
$K\asymp1/\eps$, their minimum divided by the tagged bound is of order
$\min\{1,\ell_i/\log(e/\eps)\}$.

For failure probability $0<\delta\le1/10$, set $s=\lceil\log(1/\delta)\rceil$, $D=d+s$ and
$L_x=\log(e/x)$. Compare the search cost $dL_\eps+s$ for $d$ locations with the clean
numerator $D$. Their ratio is
\begin{equation}\label{eq:H}
 H_\eps=\frac{dL_\eps+s}{D}=1+\frac dD\log(1/\eps).
\end{equation}
The effective sample size credits each row up to its full tagged value $\rho_i$.
\begin{equation}\label{eq:value}
 \boxed{\displaystyle
 B_t(\eps)=n+\sum_{i=1}^{nt}w_i(\eps),\qquad
 w_i(\eps)=\rho_i\min\{1,\ell_i/H_\eps\}.}
\end{equation}

\begin{theorem}[Matching bounds for every disclosed sequence]\statementlabel{thm:main}
There are universal constants $c,C>0$. For every class and confidence level there is one rule
such that for every disclosed sequence, deterministic $t\ge0$ and $0<\eps\le1/1024$,
\begin{equation}\label{eq:pac}
 B_t(\eps)\ge CD/\eps
 \quad\Longrightarrow\quad
 \Pr\big\{R(f_a)\le\eps\ \text{for every }a\ge t\big\}\ge1-\delta .
\end{equation}
Conversely, for each $d$ there is a single countable VC-$d$ class such that whenever
$B_t(\eps)\le cD/\eps$, every rule fails with $\Pr\{R(f_t)>\eps\}>\delta$ on some realizable
instance. This holds even for a separate final classifier given $P$, the sequence, accuracy
and date in advance.
\end{theorem}

Protecting all later releases costs the same order as learning once. For fixed $t,\eps$,
\eqref{eq:pac} follows by Markov's inequality from the stronger bound proved in
Appendix~\ref{app:fullupper},
\begin{equation}\label{eq:mainupper}
 B_t(\eps)\ge CD/\eps
 \quad\Longrightarrow\quad
 \left\|\sup_{a\ge t}R(f_a)\right\|_s\le\eps/e,
 \qquad \|Z\|_s=(\EE|Z|^s)^{1/s}.
\end{equation}
For exact copies, Appendix~\ref{sec:uniform} gives a shrinking
bound for all releases simultaneously.

At $90\%$ confidence $L_\eps/4\le H_\eps\le L_\eps$, giving Table~\ref{tab:compare}. With
tags, replacing synthetic labels by $g(X_i)$ recovers weight $\rho_i$ per row. At $q=1/2$ the
synthetic label is a fair bit. This gives symmetric noise at rate $(1-\rho)/2$ and
$\ell=\log((1+\rho)/(1-\rho))\asymp\rho$ for $\rho\le1/2$, recovering the logarithmic loss in
Table~\ref{tab:compare} \citep{gentile,refined}.

\paragraph{The role of updating.}
With exact copies, silence can mean that $g$ is correct or that no genuine label has arrived.
In a VC-$3$ example with $n=1$ and $\rho=1/2$, freezing $g$ costs $\Theta(\log(1/\eps)/\eps)$
rows even for a separate final classifier. Updates need only $\Theta(1/\eps)$
(Appendix~\ref{app:frozen}).

\section{When does losing the tags matter?}\label{sec:consequences}

\paragraph{A constant mixture.}
Fix $\rho>0$, $q$ and $p=(1-\rho)q$. For seed size $n\le c_0D/\eps$ with $c_0$ small,
Theorem~\ref{thm:main} gives the required number of mixed examples up to constants,
\begin{equation}\label{eq:constant}
 \underbrace{\frac{D}{\rho\eps}}_{\text{visible sources}}\,
 \underbrace{\max\left\{1,\frac{H_\eps}{\log(1+\rho/p)}\right\}}_{\text{cost of losing the tags}} .
\end{equation}
For $p=0$ the multiplier is one. Rounding to full batches preserves the rate.

\begin{table}[t]
\caption{At $\rho_j=1/j$, varying $q_j$ gives three outcomes. Minimax orders at $90\%$ confidence as $t\to\infty$ for known probabilities, fixed $n,d$ and $0<c\le1/2$.}\label{tab:outcomes}
\centering\small
\begin{tabular*}{\linewidth}{@{\extracolsep{\fill}}lllll@{}}
\toprule
Source tags & Flip rate $q_j$ & Evidence $\ell_j$ & Error at $t$ & Outcome\\
\midrule
Visible & Any & Unneeded & $1/\log t$ & Clean rate\\
Hidden & $0$ & $\infty$ & $1/\log t$ & Clean rate\\
Hidden & $c/j^2$ & $\asymp\log j$ & $1/\log t$ & Clean rate\\
\midrule
Hidden & $c/j$ & $\asymp 1$ & $(\log\log t)/\log t$ & Slower learning\\
\midrule
Hidden & $c$ & $\asymp 1/j$ & $\Theta(1)$ & Positive floor\\
\bottomrule
\end{tabular*}
\end{table}
As $\eps\downarrow0$ at fixed confidence, the overhead stays bounded exactly when
$p/\rho=O(\eps^a)$ for some $a>0$, even for mixtures varying with $\eps$. This is equivalent
to $\ell\gtrsim L_\eps$. For $s\ge dL_\eps$, the higher clean benchmark gives $H_\eps\le2$,
so a likelihood ratio bounded away from one suffices.

\paragraph{A criterion for arbitrary sequences.}
Of the expected genuine count $M$ (seed rows have $\ell_i=\infty$), let a fraction $b$ come
from rows with $\ell_i\ge aH_\eps$, $0<a\le1$. Then $ab\le B_t(\eps)/M\le a+b$. Thus a
constant fraction of the value survives exactly when a constant fraction of $M$ has
$\ell_i\gtrsim H_\eps$. This compares values at a given date. If $M$ grows as $\log t$,
doubling it can take until about $t^2$.

\subsection{One stream, three outcomes}

With $\rho_j=1/j$ and $q_j>0$, the log likelihood ratio in generation $j\ge2$ is
$\log(1+1/[(j-1)q_j])$. For $q_j=c/j^2$ this grows as $\log j$. For $q_j=c/j$ it tends to a
constant. With a fixed positive $q$ it decays as $1/j$. Table~\ref{tab:outcomes} gives the
resulting rates.

To test consistency we only need divergence of the sum in \eqref{eq:value} at each fixed
accuracy. We can remove the accuracy dependence using
\[
 I_i=\rho_i^2/u_i=\rho_i(1-e^{-\ell_i}), \qquad I_i/H_x\le w_i(x)\le 2 I_i .
\]
Set $I_i=0$ if $\rho_i=0$. The bounds follow from
$\frac12\min\{1,z\}\le1-e^{-z}\le\min\{1,z\}$ for $z\ge0$. For fixed $q>0$, $q\le u_i\le1$,
so $\rho_i^2\le I_i\le\rho_i^2/q$. With exact copies $I_i=\rho_i$.

\begin{corollary}[Consistency]\statementlabel{cor:consistency}
For a fixed disclosed sequence and finite seed, almost-sure consistency on every finite-VC
realizable problem is possible if and only if $\sum_i I_i=\infty$. Otherwise even convergence
in mean can fail.
\end{corollary}
\begin{proof}
Fix $\delta=1/10$. Under divergence, \eqref{eq:mainupper} makes the expected future supremum
tend to zero. The suprema decrease, hence converge to zero almost surely. Otherwise take two
targets differing on one of two inputs, of mass $a>0$. Their transcript affinity is at least
$1-a(n+\sum_i I_i)$ at every date by Appendix~\ref{app:confidence}. Small $a$ keeps the
average testing error above $1/10$, so one target has positive limsup expected risk.
\end{proof}

\begin{figure}[t]
\centering
\begin{tikzpicture}[font=\small]
\begin{scope}[x=.515cm,y=2.97cm]
\node[font=\small\bfseries] at (4.15,1.57) {(a) Value retained without a tag};
\draw[gray!50,dashed] (0,1)--(2,1);
\draw[black!65,thick] (2,1)--(9.7,1);
\draw[inkblue,very thick] (0,0)--(2,1);
\draw[lake,very thick,densely dashed] (0,0)--(5,1);
\draw[rust,very thick,dash pattern=on 4pt off 2pt on 1pt off 2pt] (0,0)--(8,1);
\draw[->] (0,0)--(9.95,0);
\draw[->] (0,0)--(0,1.37);
\foreach \x in {0,2,5,8}{\draw (\x,0)--++(0,-.03) node[below] {\x};}
\node[left] at (0,1) {$1$};
\node[rotate=90] at (-1.22,.63) {$w_i/\rho_i$};
\node[below] at (4.7,-.21) {Log likelihood ratio $\ell_i$};
\foreach \k/\col in {2/inkblue,5/lake,8/rust}{
\fill[\col] (\k,1) circle (1.85pt);
\node[font=\footnotesize,text=\col] at (\k,1.16) {$H{=}\k$};}
\end{scope}
\begin{scope}[shift={(7.75cm,0cm)},x=2.65cm,y=2.97cm]
\node[font=\small\bfseries] at (1.02,1.57) {(b) Rates for declining shares};
\fill[lake!13] (0,0)--(1,1)--(2.16,1)--(2.16,0)--cycle;
\fill[orange!23] (0,0)--(0,.5)--(1,1)--cycle;
\fill[rust!10] (0,.5)--(1,1)--(2.16,1)--(2.16,1.34)--(0,1.34)--cycle;
\draw[thick,rust] (0,.5)--(1,1)--(2.16,1);
\draw[thick,lake,dashed] (0,0)--(1,1);
\draw[->] (0,0)--(2.27,0);
\draw[->] (0,0)--(0,1.42);
\foreach \x in {0,1,2}{\draw (\x,0)--++(0,-.03) node[below] {\x};}
\node[left] at (0,1) {$1$};
\node[left] at (0,.5) {$\frac12$};
\node[rotate=90] at (-.31,.67) {Share exponent $\alpha$};
\node[below] at (1.08,-.21) {Flip exponent $\beta$};
\node[text=lake,font=\small\bfseries] at (1.53,.42) {Clean rate};
\node[font=\fontsize{9}{10.5}\selectfont\bfseries,rotate=39] at (.379,.519) {Slower learning};
\node[text=rust,font=\footnotesize\bfseries] at (.47,1.24) {Error floor};
\foreach \x/\col in {0/rust,1/black,2/lake}{
 \fill[\col,draw=white,line width=.5pt] (\x,1) circle (2.65pt);}
\node[font=\footnotesize,anchor=west,text=rust] at (.018,1.01) {$c$};
\node[font=\footnotesize] at (1.09,1.15) {$c/j$};
\node[font=\footnotesize,text=lake] at (1.91,1.15) {$c/j^2$};
\end{scope}
\end{tikzpicture}%
%
\caption{(a) At $\ell_i=2$ the same row is worth $\rho_i$ when $H_\eps=2$, but only $\rho_i/4$ at $H_\eps=8$. (b) For $\rho_j=j^{-\alpha}$ and $q_j=cj^{-\beta}$, the dots at $\alpha=1$ give the positive flip rates in Table~\ref{tab:outcomes}. The solid boundary is learnable. The dashed line, including $(1,1)$, gives slower learning.}\label{fig:phase}
\end{figure}
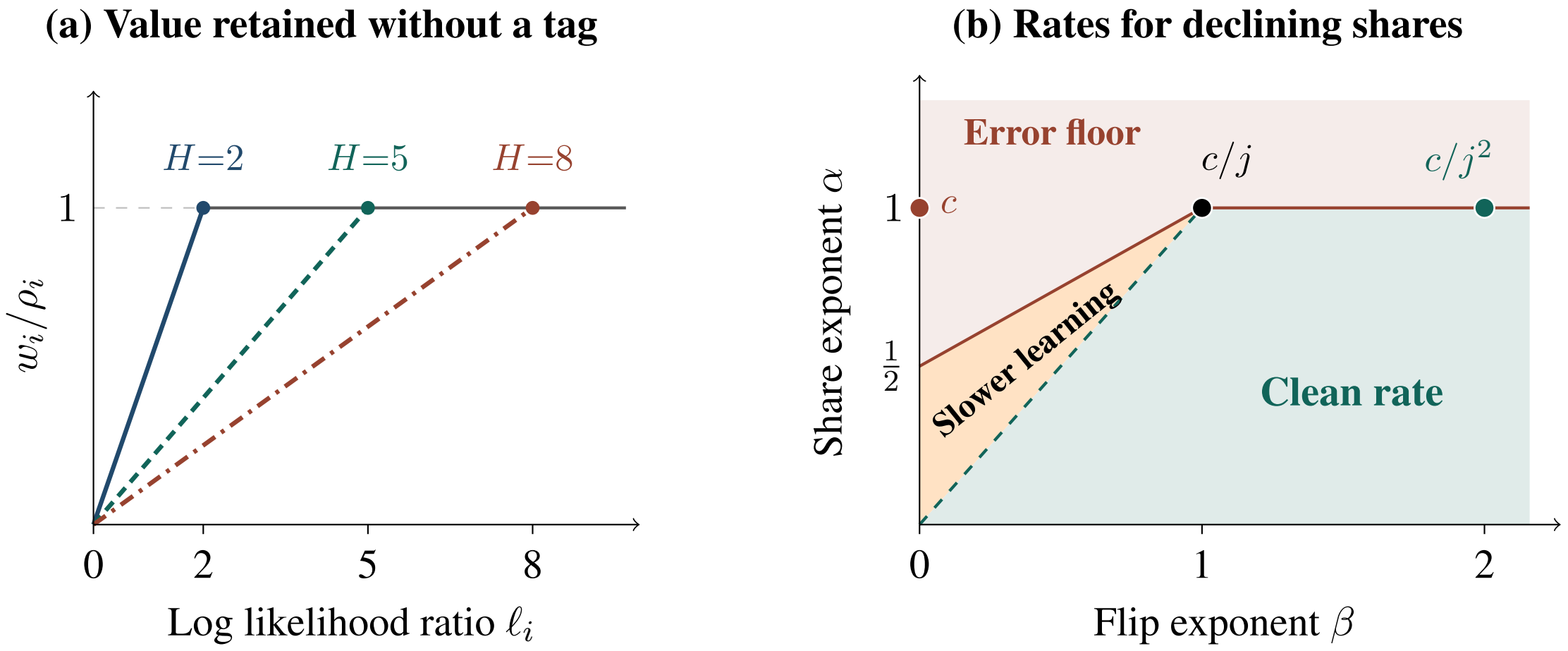

\subsection{Rates for declining shares}

Let $\rho_j=j^{-\alpha}$, $q_j=c j^{-\beta}$ with $\alpha>0$, $\beta\ge0$ and $0<c\le1/2$.
Put $z=2\alpha-\min\{\alpha,\beta\}$ and $M_z(t)=\sum_{j\le t}j^{-z}$. Each row has
$I_i\asymp j^{-z}$, so consistency is possible exactly when $z\le1$. Figure~\ref{fig:phase}
separates the two learnable regimes. Fix $n,d,\delta,\alpha,\beta,c$.

\paragraph{Clean rate.}
If $\beta>\alpha$ and $\alpha\le1$, the optimal error is of order $1/M_\alpha(t)$.
Generations $\lceil\sqrt t\rceil$ through $t$ carry a constant fraction of the genuine mass
and have $\ell_j\gtrsim\log t$. At this error $H_\eps=O(\log t)$, so the criterion above
applies. The tagged benchmark gives the converse.

\paragraph{Slower learning.}
For $\beta\le\alpha$ and $z\le1$, the optimal error is of order $\log(eM_z(t))/M_z(t)$.
Indeed $\ell_j$ is bounded for $j\ge2$ and $\rho_j\ell_j\asymp j^{-z}$, so $B_t(\eps)\asymp
n[1+M_z(t)/L_\eps]$. Substitute small and large multiples of the claimed rate in
Theorem~\ref{thm:main}. At $\alpha=\beta=1$ the error is of order $(\log\log t)/\log t$, even
though $\sum_{i\le nt} I_i$ grows as fast as with exact copies.

\section{Learning from disagreements}\label{sec:method}

The learner works in stages. At scale $x$ it collects order $D/x$ effective examples by
\eqref{eq:value}, updates once, then halves $x$. The learner sets $x$ without observing its
own risk.

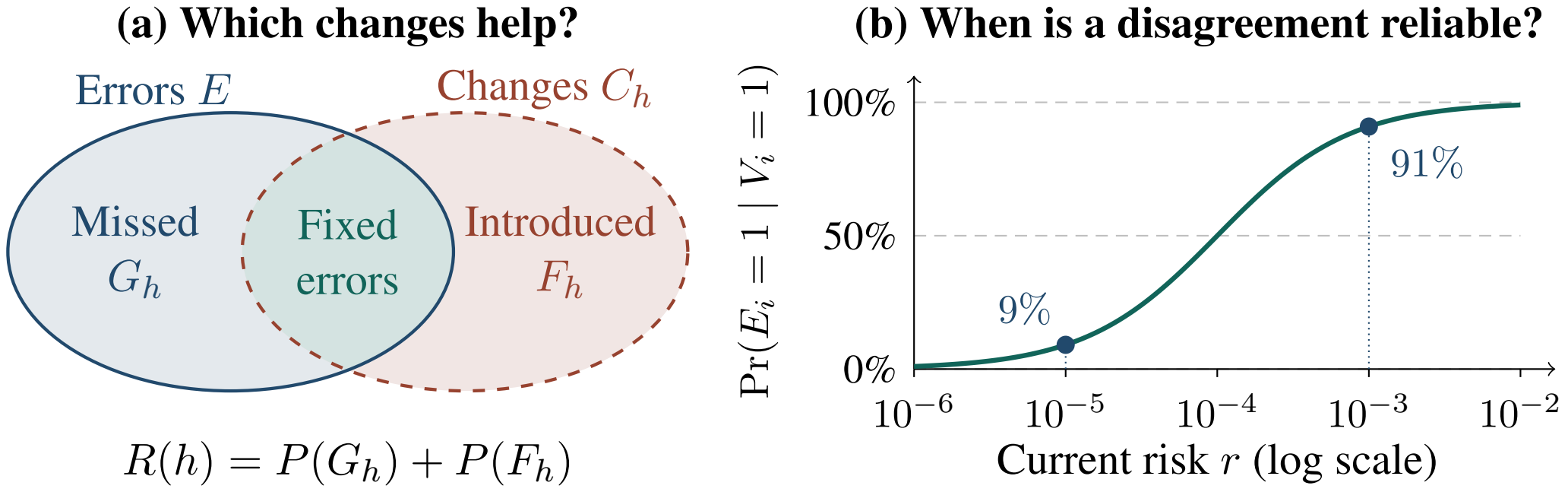
\begin{figure}[t]
\centering
\begin{tikzpicture}[font=\small]
\begin{scope}[x=1cm,y=1cm]
\node[font=\small\bfseries] at (0,1.96) {(a) Which changes help?};
\fill[inkblue!12] (-1.02,0) ellipse (1.94 and 1.21);
\fill[rust!13] (1.02,0) ellipse (1.94 and 1.21);
\begin{scope}
\clip (-1.02,0) ellipse (1.94 and 1.21);
\fill[lake!18] (1.02,0) ellipse (1.94 and 1.21);
\end{scope}
\draw[inkblue,thick] (-1.02,0) ellipse (1.94 and 1.21);
\draw[rust,thick,dashed] (1.02,0) ellipse (1.94 and 1.21);
\node[inkblue] at (-1.69,1.413) {Errors $E$};
\node[rust] at (1.72,1.413) {Changes $C_h$};
\node[align=center,inkblue] at (-1.85,0) {Missed\\$G_h$};
\node[align=center,lake] at (0,0) {Fixed\\errors};
\node[align=center,rust] at (1.85,0) {Introduced\\$F_h$};
\node at (0,-1.84) {$R(h)=P(G_h)+P(F_h)$};
\end{scope}
\begin{scope}[shift={(4.93cm,-1.02cm)},x=1.32cm,y=2.32cm]
\node[font=\small\bfseries] at (1.88,1.284) {(b) When is a disagreement reliable?};
\foreach \p/\lbl in {0/0,.5/50,1/100}{
 \draw[gray!50,densely dashed] (0,\p)--(4,\p);
 \node[anchor=east,font=\footnotesize] at (0,\p) {\lbl\%};}
\draw[->] (0,0)--(4.23,0);
\draw[->] (0,0)--(0,1.1);
\foreach \p/\k in {0/6,1/5,2/4,3/3,4/2}{
 \draw (\p,0)--(\p,-.03) node[below,font=\footnotesize] {$10^{-\k}$};}
\node[rotate=90,font=\footnotesize] at (-1.03,.52) {$\Pr(E_i=1\mid V_i=1)$};
\node at (2,-.354) {Current risk $r$ (log scale)};
\draw[lake,very thick] plot[domain=0:4,samples=90,smooth] (\x,{1/(.9999+pow(10,2-\x))});
\foreach \p/\rate in {1/.09091,3/.90917}{
  \draw[inkblue,densely dotted] (\p,0)--(\p,\rate);
  \fill[inkblue] (\p,\rate) circle(2.25pt);}
\node[font=\footnotesize,inkblue,anchor=south east] at (1.02,.102) {$9\%$};
\node[font=\footnotesize,inkblue,anchor=north west] at (3.03,.9) {$91\%$};
\end{scope}
\end{tikzpicture}%
%
\caption{(a) Only the two outer regions are errors of $h$. (b) A disagreement is $10^4$ times as likely on an error as on a correct prediction. When $r$ falls from $10^{-3}$ to $10^{-5}$, the chance that a disagreement identifies an error falls from $91\%$ to $9\%$.}\label{fig:corrections}
\end{figure}

Within a stage we freeze $g$, so every disagreement concerns the same error set
$E=\{g\ne\opt\}$. A candidate $h$ proposes changes on $C_h=\{h\ne g\}$. Each change fixes a
mistake inside $E$ and creates one outside it (Figure~\ref{fig:corrections}a). Thus
\[
 R(h)=P(\underbrace{E\setminus C_h}_{G_h})+P(\underbrace{C_h\setminus E}_{F_h}),\qquad
 R(g)-R(h)=\EE_X\big[(2\ind_E(X)-1)\ind_{C_h}(X)\big].
\]
We know where $h$ would change a prediction. Was $g$ wrong there?

\subsection{Estimating the gain from a proposed change}

By \eqref{eq:gap}, the mean of $V_i$ given $X_i,g$ is $p_i+\rho_i E_i$. Subtracting the
background and dividing by the gap gives, on rows with $\rho_i>0$,
\[
 U_i=\frac{V_i-p_i}{\rho_i},\qquad
 \EE[U_i\mid X_i,g]=E_i,\qquad
 \operatorname{Var}(U_i\mid X_i,g)\le\frac{u_i}{\rho_i^2}=\frac1{I_i}.
\]
This is the unbiased loss correction of \citet[Lemma~1]{natarajan} applied to error bits. At
$\rho_i=1\%$ and $q_i=10\%$ it gives $-9.9$ or $90.1$. To limit the influence of noisy
estimates we weight each gain by the reciprocal variance bound $I_i$. For fixed $h$,
\begin{equation}\label{eq:weakscore}
 Z(h)=\sum_i I_i(2U_i-1)\ind_{C_h}(X_i),\qquad
 \EE[Z(h)\mid g]=(R(g)-R(h))\sum_i I_i.
\end{equation}

\paragraph{When comparison suffices.}
Suppose $\sum I_i\gtrsim(dL_x+s)/x$. Reserve the shortest prefix reaching half this mass. On
its first $k=\lceil(dL_\eta+s)/\eta\rceil$ inputs, $\eta=x/C_0$ for large $C_0$, take one
representative per labeling realized by $\HH$. One matches $\opt$ on these inputs and has
small risk by a relative VC bound.

On the independent suffix each term of $Z(\opt)-Z(h)$ has mean $I_iR(h)$ and second moment at
most $5I_iR(h)$. Apply Bernstein's inequality over $\exp\{O(dL_x+s)\}$ choices, then average
over the prefix. The winner's risk has $L_s$ norm at most $x/2$ conditional on the history at
stage start (Appendix~\ref{app:fullupper}).

For \emph{weak evidence} ($\ell_i<\log 1024$), $I_i\asymp H_xw_i(x)$. Thus order $D/x$
effective examples pay for this comparison since $H_xD=dL_x+s$. For exact copies, however,
$I_i=w_i(x)$. This argument would spend an extra factor $H_x$. Strong evidence calls for a
more selective update.

\subsection{Using strong evidence without spoiling correct predictions}

Should we change every disputed prediction? Write $r=R(g)$. When $p_i+\rho_i r>0$,
\[
 \Pr(E_i=1\mid V_i=1,g)=\frac{r u_i}{r u_i+(1-r)p_i}.
\]
For fixed $p_i>0$ this tends to zero as $r$ vanishes (Figure~\ref{fig:corrections}b). We keep
some agreements to penalize changes where $g$ is already correct.

\paragraph{How many agreements to keep.}
Keep all disagreements. If we keep each agreement independently with probability $a$, a
disagreement rate $v$ becomes $v/[v+a(1-v)]$. Choosing $a=u_i$ makes disagreements common on
mistakes while keeping them rare elsewhere. For $\ell_i\ge\log 1024$,
\[
 \Pr(V_i=1\mid X_i,g,\mathrm{kept})\
 \begin{cases}
 =1/(2-u_i)\ge 1/2 & X_i\in E,\\
 \le p_i/u_i=e^{-\ell_i}\le1/1024 & X_i\notin E .
 \end{cases}
\]
The cutoff $1/4$ separates these ranges. On each block maximize over $h\in\HH$
\begin{equation}\label{eq:strongscore}
 \sum_{i\ \mathrm{kept}} b_i(V_i-1/4)\ind_{C_h}(X_i),\qquad b_i=\min\{1,\ell_i/H_x\}.
\end{equation}
A change earns $3b_i/4$ on a disagreement and loses $b_i/4$ on a retained agreement. The
cutoff $\log 1024$ selects the method. Even strong rows can have $b_i<1$ at fine scales.

How much weight survives? At every input the retention probability is between $u_i$ and
$2u_i$. The expected retained weight is therefore of order $b_i
u_i=w_i(x)/(1-e^{-\ell_i})\asymp w_i(x)$.

\paragraph{Why three fits.}
Split the strong rows into three disjoint blocks of comparable $\sum b_i u_i$ and vote. A
majority errs only where two fits err together. On clean data, controlling this overlap
avoids a logarithmic loss \citep{adenali,rawal}. Our fits see biased inputs and may make
training errors. Appendices~\ref{app:vote} and~\ref{app:fullupper} handle both difficulties.

\subsection{When to release the next classifier}

We can afford to use just one group. At the update it carries at least $AD/(2x)$ weight,
enough for either method when $A$ is large. In Algorithm~\releasealgref{} the date and group
depend only on disclosed probabilities, so rows stay independent given the history at stage
start.

\par\medskip\noindent
\begin{minipage}{\linewidth}
\small\setlength{\parindent}{0pt}\setlength{\parskip}{2.5pt}
\refstepcounter{releasealg}\label{alg:stages}
\hrule height .8pt\kern3pt
\textbf{Algorithm \thereleasealg.} One release rule for all accuracies and deadlines\par
\kern3pt\hrule\kern3pt
\textbf{Initialize.} Set $x\gets\min\{1,D/n\}$ and $\mathcal S\gets\varnothing$. Release the
majority $g$ of consistent fits on three disjoint seed thirds (any fixed $g$ if $n<3$).\par
\textbf{At each batch.} Add inputs, probabilities and disagreements to $\mathcal S$. If
\mbox{$\sum_{i\in\mathcal S}w_i(x)<AD/x$}, release $g$ again and wait for the next batch.\par
\textbf{Choose.} Split positive-weight rows at $\ell_i=\log 1024$. Use the group with larger
total $w_i(x)$, favoring strong rows in a tie.\par
\hangindent=1.3em\hangafter=0
\textbf{Strong} ($\ell_i\ge\log 1024$). Split into thirds by $b_i u_i$ mass. Keep all
disagreements and each agreement with probability $u_i$. Maximize \eqref{eq:strongscore} per
block. Set $g$ to the majority vote.\par
\hangindent=1.3em\hangafter=0
\textbf{Weak.} Reserve the shortest prefix reaching half the $I_i$ mass. Take one fit per
labeling of the first $k$ inputs as above. Set $g$ to the fit maximizing \eqref{eq:weakscore}
on the suffix.\par
\textbf{Release} the new $g$, clear $\mathcal S$ and halve $x$.\par
\kern3pt\hrule height .8pt
\end{minipage}\par

\paragraph{Why one update suffices at each scale.}
We maintain $\|R(g)\|_s\le Kx$ for an absolute $K$. The challenging case is the strong
update. Write $m\asymp AD/x$ for the smallest block mass $\sum b_i u_i$. Conditional on the
starting history, the new majority $g'$ satisfies
\begin{equation}\label{eq:localbound}
 \|R(g')\|_{s\mid\mathrm{history}}\le
 \frac C m\left[D+
 \underbrace{d\log(e+mr/d)}_{\text{missed corrections}}
 +\underbrace{\frac{d\log(e+H_xm/d)}{H_x}}_{\text{new errors}}\right].
\end{equation}
Missed corrections lie in $E$, with expected retained weight $O(mr)$. New errors can occur
anywhere else. On such an error the score gain over $\opt$ is $b_i(V_i-1/4)$. Adding $b_i/8$
per error leaves $b_i(V_i-1/8)$. At a correct input, conditional on retention,
$\EE\exp\{H_xb_i(V_i-1/8)/2\}\le1$ since $H_x b_i\le\ell_i$ and the disagreement probability
is at most $e^{-\ell_i}$. This divides the log trace count by $H_x$.

For analysis alone, mark a retained input $z$ with probability $b_i u_i/a_i(z)$ where
$a_i(z)\ge u_i$ is its retention probability. The joint law of a mark and $X_i\in U$ is $b_i
u_iP(U)$. Marks restore the original input law and their expected mistake count given the fit
and data is at most the weighted count. Applying the three-fit bound to them yields
\eqref{eq:localbound}.

Taking norms over histories gives $\|R(g')\|_s\le Cx[1+\log(e+AK)]/A\le Kx/2$. At a
prescribed date the stage is deterministic. Summing over later scales bounds the future
supremum in $L_s$ by $2Kx$. While $x>\eps/(2eK)$ the total weight so far at accuracy $\eps$
is $O(D/\eps)$, proving \eqref{eq:mainupper} (Appendix~\ref{app:fullupper}).

\section{Why no release rule can use fewer examples}\label{sec:lower}

We recover the two terms in the minimum defining $w_i(\eps)$ by giving a learner one hidden
location to find in each of $d$ groups. The first limit comes from how rarely the learner
sees a genuine label. The second comes from how little one disagreement can reveal.

Take $d$ disjoint countably infinite groups and a negative anchor. Each target is positive at
exactly one point per group. This countable class shatters one point per group but no pair
within a group, so its VC dimension is $d$. Let $K=\lfloor1/(8\eps)\rfloor\ge128$. Sample
uniformly from the first $K$ points of each group and choose each positive independently and
uniformly among them, adapting \citet[Theorem~6]{gentile}.

Fix a group. Reveal the other locations and the learner's coins. Given the same history, the
learner uses the same classifier under every remaining target, even if it can update at each
row. Thus the following bounds hold for every posterior $(\pi_1,\ldots,\pi_K)$ on the
location. Count seed rows with $\rho_i=1$ and omit zero-share rows.

\paragraph{Reveal the source.}
Only genuine labels carry information. Such a label says whether a queried point is the
positive one. By concavity of binary entropy $h$ in nats, the conditional information in row
$i$ is at most
\begin{equation}\label{eq:entropy}
 \frac{\rho_i}{dK}\sum_{a=1}^K h(\pi_a)
 \le\frac{\rho_i}{d}h(1/K)\le\frac{\rho_i\log(eK)}{dK}.
\end{equation}

\paragraph{Hide the source.}
For $p_i>0$, compare with a reference in which the entire group is negative. Only one point
changes the row law. At this point the disagreement probabilities are $p_i,u_i$ in some
order. Either directed divergence is bounded by their sum,
\[
 \rho_i\left(\ell_i+\log\frac{1-p_i}{1-u_i}\right)\le 2\rho_i\ell_i,
\]
since $1-u_i\ge p_i$. Averaging divergence to this common reference over targets and inputs
bounds the information by $2\rho_i\ell_i/(dK)$.

\paragraph{Putting the limits together.}
Write $B=B_t(\eps)\le cD/\eps$, $L=L_\eps$ and $H=H_\eps$. For $s\le d$, $L/2\le H\le L$.
Summing the smaller bound on each row by the chain rule gives at most
\[
 \sum_i\frac{\rho_i}{dK}\min\{\log(eK),2\ell_i\}
 \le \frac{2LB}{dK}\le Cc\log K .
\]
With $c$ small, Fano's inequality forces error probability at least $1/2$ in each group.
Decode the output to the nearest singleton per group. Each wrong decision costs at least one
wrong prediction. The expected fraction of wrong decisions is at least $1/2$, hence with
probability at least $1/3$ the fraction is at least $1/4$. The risk then exceeds $\eps$.

\paragraph{Higher confidence.}
For $d<s\le dL$, condition on seeing no genuine positive on the rows with $\ell_i\ge H$. This
event has probability at least $e^{-s/8}$ and leaves the prior uniform. Even revealing the
sources on those rows now gives only $O(\rho_i/(dK))$ information per row, since a genuine
label merely excludes a location. The same argument gives conditional failure at least $1/3$.
For $s>dL$, $H<2$ and a two-target test suffices. Appendix~\ref{app:confidence} proves these
claims and the converse with visible sources.

\section{Learning without the genuine shares}\label{sec:hidden}

Can we time updates without $\rho_i$? By \eqref{eq:gap}, $\Pr(V_i=1\mid g)=p_i+\rho_iR(g)$.
With exact copies the count stops at zero risk. With flips, even a perfect classifier can see
many disagreements.

\subsection{Exact copies and data-dependent update times}

Set $q_i=0$. Let the source choose $A_i$ from the entire past, including $g$, before the next
independent input is drawn. Write $G_t=\sum_{i\le nt} A_i$ for the unobserved genuine count.

\begin{theorem}[No schedule needed for exact copies]\statementlabel{thm:adaptive}
For each integer $p\ge1$ one rule, given neither probabilities nor counts, satisfies for
every deterministic integer $k\ge0$
\[
  \left\|\sup_{t:G_t\ge k}R(f_t)\right\|_p
  \le C\min\left\{1,\frac{d+p}{n+k}\right\}.
\]
The empty supremum is zero. The rate is sharp up to constants even with source tags.
\end{theorem}

Every disagreement certifies an error \citep{amin,mansouri}. For a fixed share,
\citet[p.~4]{iseulaxa} use an initial wait for disagreements to set a doubling schedule. When
genuine labeling stops and restarts, the first wait may tell us little about the next.

Our rule counts twice after each update. The first $K$ disagreements identify mistakes to
correct, where $K$ is a large multiple of $d+p$. The wait for the next $K$ determines how
many inputs to use to protect correct predictions. On three disjoint blocks from this second
wait, minimize changes to $g$ subject to the first $K$ corrections. Release the majority.

Because the second wait depends on its inputs, Appendix~\ref{sec:clock} controls all dyadic
prefixes and bounds the chance of choosing a short one. For analysis, make all labels genuine
after any finite horizon. At risk $r>0$ the waits then take $O(K/r)$ genuine labels in
expectation and the update contracts risk in a high moment. The resulting bound on the last
visit above each risk level is uniform in the horizon.

Theorem~\ref{thm:adaptive} fixes $k$ in advance. One event covering every realized count
needs the larger numerator $d+\log(1/\delta)+\log\log(e+G_t/n)$ (Appendix~\ref{sec:uniform}).
For independent sources, conditioning on the source path and averaging at $p=1$ gives
\[
 \EE\sup_{a\ge t}R(f_a)\le Cd/(n+\textstyle\sum_{i\le nt}\rho_i).
\]

\subsection{Finding the informative periods}

Return to independent sources with deterministic nonincreasing shares. Write
\[
 T=nt,\ S_T=\sum_{i\le T}\rho_i^2,\ J=\log(eT),\quad
 U=\frac{d+\log(1/\delta)}{\eps},\quad
 V=\frac{d\log(e/\eps)+\log(1/\delta)}{\eps}.
\]

\begin{table}[!ht]
\caption{Totals needed for error $\eps$ at a prescribed date with confidence $1-\delta$. Worst-case orders over independent sources with nonincreasing shares, $n\le cU$. Constants may depend on $q$. Lower bounds are capped at $T$.}\label{tab:shares}
\centering\small
\renewcommand{\arraystretch}{1.13}
\begin{tabular*}{\linewidth}{@{\extracolsep{\fill}}llcc@{}}
\toprule
Generated label & Total through row $T$ & Shares given & Shares hidden\\
\midrule
Exact copy & $\sum_{i\le T}\rho_i$ & $U$ & $U$\\
Sampled, fixed $q>0$ & $\sum_{i\le T}\rho_i^2$ & $V$ & $V+\sqrt{JV}$\\
\bottomrule
\end{tabular*}
\end{table}

Table~\ref{tab:shares} asks what the total alone guarantees. A particular schedule can do
better. For instance, if $\rho_i=1$ throughout, $U$ examples suffice even for $q>0$.

For exact copies apply Theorems~\ref{thm:main} and~\ref{thm:adaptive}, a Chernoff bound on
$G_t$ and Markov's inequality with $p=s$. Now fix a known $0<q\le1/2$. With disclosed shares
$S_T\gtrsim_q V$ suffices since $H_\eps w_i(\eps)\ge I_i\ge\rho_i^2$. For the worst case take
$\rho_i=a\min\{1,\sqrt{V/T}\}$ with small $a>0$. Then $H_\eps w_i(\eps)\lesssim_q\rho_i^2$
and Theorem~\ref{thm:main} applies.

\begin{theorem}[Cost of an unknown decreasing share]\statementlabel{thm:hidden}
For every $0<\delta\le1/10$ one rule independent of the deadline and accuracy satisfies, at
each prescribed $t\ge1$ in the range of Theorem~\ref{thm:main},
\[
n\ge CU\quad \text{or}\quad S_T\ge C_q\Big(\underbrace{V}_{\text{known
shares}}+\underbrace{\sqrt{JV}}_{\text{extra cost}}\Big)
 \quad\Longrightarrow\quad \Pr\{R(f_t)>\eps\}\le\delta .
\]
If $n\le cU$, every rule fails with probability greater than $\delta$ on some realizable
VC-$d$ problem and some nonincreasing schedule with
$S_T\ge c_q\min\{T,V+\sqrt{JV}\}$. The schedule may be constant within each generation.
\end{theorem}

The cost of finding informative periods dominates when $\log T\gg V$.

\paragraph{Estimating the weights.}
Use signs for labels and predictions, let $\beta=1-2q$, and subtract the predictable part of
a synthetic label. The resulting score $(\widetilde Y_i-\beta g(X_i))/(1+\beta)$ has
conditional mean with the target's sign and magnitude between $q\rho_i/(1-q)$ and $\rho_i$ on
rows of positive share. In each of $O(J)$ growing blocks, correlate this score with two
candidate classifiers on a preliminary sample. The sum of absolute correlations weights their
comparison on fresh data. Estimation adds $O(J)$ to the bound on the sum of squared weights.
Solving $S_T^2\gtrsim_q V(S_T+J)$ gives the threshold.

For the converse, place the signal on a random subset of scales. A scale selected with
probability $a$ contributes constant squared mass when present, yet contributes only order
$a^2$ to a bound on the divergence between the mixed experiments. The bound also scales with
the probability that the two targets disagree. The square-root logarithm has a precedent in
Gaussian testing over the monotone cone \citep[Proposition~2]{wei}. Here the additional
disagreement factor yields the dependence on classification accuracy.
Appendices~\ref{sec:pilot-tournament}--\ref{sec:batch} prove both directions, including the
effect of the clean seed.

\paragraph{One infinite stream.}
A different hard schedule at each deadline would leave open eventual learning on every fixed
schedule. Appendix~\ref{sec:infinite} constructs, for each learner, a single unknown
decreasing schedule with $\sum_i\rho_i^2=\infty$ on which it fails. Knowing the shares
suffices by Corollary~\ref{cor:consistency}.

Suppose we can record the generator's actual draw even on genuine rows. At a recorded flip,
substitute $g(X_i)$ for the displayed label. This simulates exact copying with genuine share
$(1-q)\rho_i$ on recorded rows. For fixed $n$ and known $q>0$, a cumulative cap $B(T)$
permits one consistent rule for all unknown nonincreasing schedules with
$\sum_i\rho_i^2=\infty$ exactly when $\liminf_{T\to\infty} B(T)/\sqrt T>0$
(Table~\ref{tab:budget}, Appendix~\ref{sec:records}).

\paragraph{Scope.}
The input law and target are fixed. Noise in genuine labels would invalidate the certificate
used for exact copies. For varying flip rates Theorem~\ref{thm:main} assumes both sequences
are known. The cost of hiding both remains open.

\clearpage
\bibliography{refs}

@inproceedings{amin,
 author={Kareem Amin and Alex Bie and Weiwei Kong and Umar Syed and Sergei Vassilvitskii},
 title={Learning from Synthetic Data: Limitations of {ERM}},
 booktitle={Algorithmic Learning Theory}, series={PMLR}, volume={313},
 pages={1--23}, year={2026}, url={https://proceedings.mlr.press/v313/amin26a.html}}

@misc{iseulaxa,
 author={Maciej Nowicki and {Eve}},
 title={{Iseul{\'a}xa -- Minimax-Optimal All-Round Recursive PAC Learning: A Solution to the Open Learning-Rate Problem of Amin, Bie, Kong, Syed and Vassilvitskii (ALT 2026) under Unknown Synthetic Data Contamination}},
 howpublished={Zenodo, version 1, December 7},year={2026},
 url={https://doi.org/10.5281/zenodo.24951372}}

@article{hanneke,
 author={Steve Hanneke},title={The Optimal Sample Complexity of {PAC} Learning},
 journal={Journal of Machine Learning Research},volume={17},number={38},
 pages={1--15}, year={2016},url={https://jmlr.org/papers/v17/15-389.html}}

@inproceedings{adenali,
 author={Ishaq Aden-Ali and Mikael M{\o}ller H{\o}gsgaard and Kasper Green Larsen and Nikita Zhivotovskiy},
 title={Majority-of-Three: The Simplest Optimal Learner?},
 booktitle={Conference on Learning Theory},series={PMLR},volume={247},pages={22--45},year={2024},
 url={https://proceedings.mlr.press/v247/aden-ali24a.html}}

@misc{rawal,author={Divit Rawal and Nikita Zhivotovskiy},year={2026},
 title={Majority-of-Three is Optimal},howpublished={arXiv:2606.13614},url={https://arxiv.org/abs/2606.13614}}

@article{kanabar,author={Millen Kanabar and Michael Gastpar},
 title={Model Non-Collapse: Minimax Bounds for Recursive Discrete Distribution Estimation},
 journal={IEEE Transactions on Information Theory},volume={72},number={3},pages={1817--1830},
 year={2026},doi={10.1109/TIT.2025.3649611}}

@article{shumailov,author={Ilia Shumailov and Zakhar Shumaylov and Yiren Zhao and Yarin Gal and Nicolas Papernot and Ross Anderson},
 title={{AI} models collapse when trained on recursively generated data},
 journal={Nature},volume={631},pages={755--759},year={2024},doi={10.1038/s41586-024-07566-y}}

@inproceedings{gerstgrasser,
 author={Matthias Gerstgrasser and Rylan Schaeffer and Apratim Dey and Rafael Rafailov and Tomek Korbak and Henry Sleight and Rajashree Agrawal and John Hughes and Dhruv B. Pai and Andrey Gromov and Dan Roberts and Diyi Yang and David L. Donoho and Sanmi Koyejo},
 title={Is Model Collapse Inevitable? {B}reaking the Curse of Recursion by Accumulating Real and Synthetic Data},
 booktitle={Conference on Language Modeling},year={2024},url={https://arxiv.org/abs/2404.01413}}

@inproceedings{gentile,
 author={Claudio Gentile and David P. Helmbold},
 title={Improved Lower Bounds for Learning from Noisy Examples: An Information-Theoretic Approach},
 booktitle={Annual Conference on Computational Learning Theory}, pages={104--115}, year={1998},doi={10.1145/279943.279965}}

@article{wei,author={Yuting Wei and Martin J. Wainwright and Adityanand Guntuboyina},
 title={The Geometry of Hypothesis Testing over Convex Cones: Generalized Likelihood Ratio Tests and Minimax Radii},
 journal={The Annals of Statistics},volume={47},number={2},year={2019},doi={10.1214/18-AOS1701},
 url={https://arxiv.org/abs/1703.06810}}

@article{caro,author={Matthias C. Caro},title={Binary classification with classical instances and quantum labels},
 journal={Quantum Machine Intelligence},volume={3},pages={18},year={2021},
 note={Theorem D.3 in the preprint},url={https://arxiv.org/abs/2006.06005}}

@inproceedings{duchi,author={John Duchi and Saminul Haque},
 title={An information-theoretic lower bound in time-uniform estimation},
 booktitle={Conference on Learning Theory},series={PMLR},volume={247},pages={1486--1500},year={2024},
 url={https://proceedings.mlr.press/v247/duchi24a.html}}

@misc{masked,
 author={Millen Kanabar and Michael Gastpar},
 title={Minimax Bounds for Watermarked and Masked Recursive Discrete Distribution Estimation},
 howpublished={arXiv:2608.31091},year={2026},url={https://arxiv.org/abs/2608.31091}}

@article{refined,
 author={Steve Hanneke},title={Refined Error Bounds for Several Learning Algorithms},
 journal={Journal of Machine Learning Research},volume={17},number={135},pages={1--55}, year={2016},
 url={https://www.jmlr.org/papers/v17/15-655.html}}

@inproceedings{mad,
 author={Sina Alemohammad and Josue Casco-Rodriguez and Lorenzo Luzi and Ahmed Imtiaz Humayun and Hossein Babaei and Daniel LeJeune and Ali Siahkoohi and Richard G. Baraniuk},
 title={Self-Consuming Generative Models Go {MAD}},
 booktitle={International Conference on Learning Representations},year={2024},
 url={https://arxiv.org/abs/2307.01850}}

@inproceedings{mansouri,
 author={Farnam Mansouri and Shai Ben-David},
 title={Learning from Positive and Unlabeled Examples -- Finite Size Sample Bounds},
 booktitle={Advances in Neural Information Processing Systems},volume={38},year={2025},
 doi={10.52202/085713-1722}}

@inproceedings{bakshi,
 author={Soham Bakshi and Sunrit Chakraborty},
 title={From Collapse to Improvement: Statistical Perspectives on Evolutionary Dynamics of Iterative Training on Contaminated Sources},
 booktitle={Advances in Neural Information Processing Systems},year={2026},
 url={https://arxiv.org/abs/2602.10531}}

@article{coudray,
 author={Olivier Coudray and Christine Keribin and Pascal Massart and Patrick Pamphile},
 title={Risk Bounds for Positive-Unlabeled Learning Under the Selected At Random Assumption},
 journal={Journal of Machine Learning Research},volume={24},number={107},
 pages={1--31},year={2023},url={https://www.jmlr.org/papers/v24/22-067.html}}

@inproceedings{natarajan,
 author={Nagarajan Natarajan and Inderjit S. Dhillon and Pradeep K. Ravikumar and Ambuj Tewari},
 title={Learning with Noisy Labels},
 booktitle={Advances in Neural Information Processing Systems},volume={26},year={2013}}
\clearpage
\appendix
\section{A high-probability bound for three imperfect fits}\label{app:vote}

Each fit in a correction step may make mistakes on the inputs used to measure
its changes. We need a bound that charges those mistakes at their observed count. This is the
only voting estimate needed in the proofs of Theorems~\ref{thm:main} and~\ref{thm:adaptive}.
The proof uses the overlap moments of \citet{rawal}. We include the
argument for independent, possibly different fitting rules, then reduce
imperfect fits to consistent ones by random subsampling.

\begin{lemma}[Three imperfect fits]\statementlabel{lem:tolerant}
Let $f^\star$ be a fixed binary target, $P$ an input law, and
$\mathcal H$ a binary class of VC dimension $d\ge1$. In experiment
$i\in\{1,2,3\}$, a rule returns $h_i\in\mathcal H$ using $b\ge1$ independent
inputs $X_{i1},\ldots,X_{ib}$ with law $P$ and arbitrary auxiliary information.
The three experiments are independent. Within one experiment the auxiliary
information may depend on its inputs. Define
\[
 T_i=\sum_{j=1}^b \mathbf{1}\{h_i(X_{ij})\ne f^\star(X_{ij})\},\qquad
 R(h)=P\{h\ne f^\star\}.
\]
For the pointwise majority $h_{\mathrm{maj}}$, every $k\ge0$ and every $v\ge1$,
\[
 \Pr\!\left\{R(h_{\mathrm{maj}})>C\,\frac{d+k+v}{b},
                  \ \max_{1\le i\le3}T_i\le k\right\}\le e^{-v}
\]
with a universal constant $C$.
\end{lemma}

\begin{proof}
We first prove a moment bound. Let $\mathcal C$ be a class of sets of VC
dimension at most $D\ge1$. A random set $A\in\mathcal C$ avoids its own
sample of $m$ independent $P$-inputs almost surely. Its selection may use
other information. For any independent second experiment of this kind
with output $A'$, we will show that for every integer $q\ge1$,
\begin{equation}\label{eq:tolerant-overlap}
 \big(\mathbb E[P(A\cap A')^q]\big)^{1/q}\le C_1(D+q)/m .
\end{equation}

\paragraph{Conditional inclusion probabilities.}
For an event $F$ of probability $p>0$ in the first experiment, write
$\alpha(x)=\Pr(x\in A\mid F)$. We claim that for $0<a\le1$,
\begin{equation}\label{eq:tolerant-inclusion}
 P\{\alpha>a\}\le
 \frac{C_2}{ma}\left[D\log(e/a)+\log(e/p)\right].
\end{equation}
Set $G=\{x:\alpha(x)>a\}$, $\beta=P(G)$ and, for $\beta>0$,
$Q=P(\cdot\mid G)$. Fubini's theorem gives
$\mathbb E[Q(A)\mid F]>a$, so $\Pr\{Q(A)>a/2\}\ge ap/2$.

To bound the same probability from above, let $s=\lfloor m\beta/2\rfloor$.
The chance of fewer than $s$ sample inputs in $G$ is at most
$\exp(-m\beta/8)$. Given the membership indicators and at least $s$ hits,
the first $s$ hits have law $Q^s$. For $s$ independent inputs of law $Q$,
the probability of missing some $B\in\mathcal C$ with $Q(B)>a/2$ is at most
\[
 2\exp\{C_3D\log(e+s/D)-c_3as\}.
\]
Indeed, when $as\ge16$, a fresh sample of the same size has at least
$as/4$ hits in such a missed set with probability at least $1/2$ by
the binomial lower-tail bound. Pool the two samples and split them
uniformly into equal halves. A trace containing at least $as/4$ indices
falls wholly in the second half with probability at most $2^{-as/4}$.
Sauer's lemma bounds the number of traces by
$\exp\{C_3D\log(e+s/D)\}$. Enlarging the constants covers $as<16$.
This argument applies to all possible outputs at once, regardless of how
the rule uses auxiliary information.

Since $A$ avoids every hit in $G$, the two bounds imply
\[
 ma\beta\le C_4\big[D\log(e+m\beta/D)+\log(e/(ap))\big].
\]
For $y=ma\beta/D$, use
$\log(e+y/a)\le\log(1/a)+\log(e+y)$ and
$C_4\log(e+y)\le y/2+C_5$ to obtain
\eqref{eq:tolerant-inclusion}. Integrating this inequality gives
\begin{equation}\label{eq:tolerant-inclusion-moment}
 \int\alpha^{3/2}\,dP
 =\frac32\int_0^1 a^{1/2}P\{\alpha>a\}\,da
 \le \frac{C_6}{m}\big[D+\log(e/p)\big].
\end{equation}

\paragraph{Overlap moments.}
For independent test inputs $Z_1,\ldots,Z_q$ of law $P$, independent of both
experiments, put $p_j(z_1,\ldots,z_j)=\Pr\{z_1,\ldots,z_j\in A\}$,
with $p_0=1$. Define
\[
 L_j=D+2q+\log(e/p_j),\qquad
 M_j=\mathbb E_{Z_1,\ldots,Z_j}[p_j^2 L_j^{\,q-j}],
\]
taking the integrand to be zero when $p_j=0$.
At any fixed prefix with $p_{j-1}>0$, use
$F=\{z_1,\ldots,z_{j-1}\in A\}$ in
\eqref{eq:tolerant-inclusion-moment}. Then
$p_j=p_{j-1}\alpha(Z_j)$. For $\alpha>0$,
\[
 (L_{j-1}+\log(1/\alpha))^{q-j}
 \le L_{j-1}^{q-j}\alpha^{-1/2},
\]
because $(q-j)/L_{j-1}\le1/2$. Integrating in $Z_j$ gives
$M_j\le(C_6/m)M_{j-1}$, including zero-probability prefixes. Thus
$\mathbb E p_q^2\le[C_6(D+2q+1)/m]^q$.
Apply the same argument to $A'$ and its inclusion probabilities $p'_j$.
Independence and Cauchy--Schwarz give
$\mathbb E[P(A\cap A')^q]=\mathbb E[p_qp'_q]
 \le(\mathbb E p_q^2\,\mathbb E (p'_q)^2)^{1/2}$.
This proves \eqref{eq:tolerant-overlap}.

\paragraph{Removing training mistakes.}
It suffices to treat $b\ge4$ and $k\le b/4$, since otherwise a larger
constant makes the claimed event empty. In each experiment independently,
after fitting, choose a uniform subset of $m=\lfloor b/2\rfloor$ sample
indices. Write $E_i=\{h_i\ne f^\star\}$ and set $A_i=E_i$ if the subset
avoids $E_i$, and $A_i=\varnothing$ otherwise. Each subsample has law $P^m$,
and $A_i$ avoids it. The augmented class
$\{\{h\ne f^\star\}:h\in\mathcal H\}\cup\{\varnothing\}$ has VC dimension
at most $d+1$. Indeed, deleting one point from any shattered set leaves
a set shattered by the original class, by using traces containing the
deleted point. Hence by \eqref{eq:tolerant-overlap} and the triangle
inequality, the $L_q$ norm of $W=\sum_{i<j}P(A_i\cap A_j)$ is bounded by
$C_7(d+q)/b$.

Conditionally on the original experiments, when $T_i\le k$, the chance
that the subsample omits every mistake is
\[
 \frac{\binom{b-m}{T_i}}{\binom{b}{T_i}}
   =\prod_{j=0}^{T_i-1}\frac{b-m-j}{b-j}\ge4^{-T_i}.
\]
With conditional probability at least $4^{-3k}$ on $\max_iT_i\le k$,
all three sets are preserved. In that case $R(h_{\mathrm{maj}})\le W$, since
a majority mistake requires a pair of mistakes. Therefore, for every $u>0$,
\[
 \Pr\{R(h_{\mathrm{maj}})>u,\ \max_i T_i\le k\}
 \le4^{3k}\Pr\{W>u\}.
\]
Taking $q=\lceil v+3k\log 4\rceil$ and $u=eC_7(d+q)/b$, Markov's inequality
bounds the right side by $4^{3k}e^{-q}\le e^{-v}$. Increasing $C$ gives
the stated form.
\end{proof}

\section{Achieving the bound with disclosed probabilities}\label{app:fullupper}

We prove the moment bound for the worst release after a prescribed date.
Throughout this section fix the deterministic sequence of probabilities and put
\[
 s=\lceil\log(1/\delta)\rceil,\qquad D=d+s,\qquad
 L_x=\log(e/x),\qquad H_x=\frac{dL_x+s}{D}.
\]
In particular $H_x\ge1$. Ignore all rows with $\rho_i=0$.
Write $b_i(x)=\min\{1,\ell_i/H_x\}$, $w_i(x)=\rho_i b_i(x)$ and
$B_t(x)=n+\sum_{i=1}^{nt}w_i(x)$, assigning zero weight to ignored rows.
The proof uses two facts about the choice of $H_x$. A cost proportional to
$dL_x+s$ becomes $D$ after division by $H_x$. Also, when $\ell_i$ is bounded,
$H_x w_i(x)$ is comparable to the information $I_i=\rho_i^2/u_i$ used
in a comparison of two classifiers.

\subsection{The release rule and its deterministic stages}

Let $A$ be a sufficiently large numerical constant. Put $x_0=\min\{1,D/n\}$
and $x_j=2^{-j}x_0$ for $j\ge0$. For the seed, fit a consistent member of
$\mathcal H$ on each of three disjoint blocks of size $\lfloor n/3\rfloor$,
and release their pointwise majority $g_0$. For $n<3$ use any fixed classifier.
In stage $j$ freeze $g=g_j$ and write $x=x_j$. For each fresh row record
$V_i=\mathbf 1\{\widetilde Y_i\ne g(X_i)\}$. Accumulate the weights
$w_i(x)$ of the rows in this stage alone. At the first generation boundary
with total weight at least $AD/x$, make the update described below and
start a new stage. Until then keep releasing $g$, including forever if the
threshold is never reached.

Partition a completed stage into strong rows with $\ell_i\ge\log 1024$
and weak rows with $\ell_i<\log 1024$. Use the part carrying more weight,
breaking ties deterministically. A whole generation adds at most $n\le D/x$,
so the selected rows have total weight in
\begin{equation}\label{eq:stageweightfull}
                 [AD/(2x),(A+1)D/x].
\end{equation}
The boundaries, choice of part and all splits of rows below depend only
on the disclosed probabilities. The learner can perform the splits at the
update date. In particular, no future probability is needed. Conditional on
the history at the start of a stage, its rows are independent with the same classifier
$g$. Every fit uses only its designated block, $g$ and the
specified deterministic parameters, with a fixed measurable tie rule.
Any auxiliary coins are independent across rows and blocks.

We use $\|Z\|_s=(\mathbb E|Z|^s)^{1/s}$ and denote conditioning on the
history at the start of stage $j$ by a subscript $s\mid j$ on the norm.
Write $E=\{g\ne f^\star\}$ and $r=P(E)$. Conditional on the input and
this history, $V_i$ has mean $p_i$ outside $E$ and $u_i=p_i+\rho_i$ on $E$.

\subsection{Three statistical estimates}

\paragraph{Tails and moments.}
If a nonnegative random variable $Z$ satisfies
$\Pr\{Z>a+bv\}\le C e^{-v}$ for all $v\ge1$, then
$\|Z\|_s\le a+C'bs$. Indeed, integrate the tail of
$(Z-a-b)_+$ and use $(s!)^{1/s}\le s$. This argument also holds
conditionally. For a sum $N$ of independent indicators of total mean $\mu$,
we use $\Pr\{N>2\mu+v\}\le e^{-v}$, from
$\mathbb E e^N\le\exp((e-1)\mu)$.

\paragraph{A relative VC estimate.}
Write $\Pi(k)$ for the growth function of $\mathcal H$. Sauer's lemma gives
$\log(2\Pi(2k))\le C d\log(e+k/d)$, including $k<d$.
For $k$ independent inputs of law $P$, write $N_k(h)$ for the number
of mistakes of $h$ against $f^\star$. For $v\ge1$,
\begin{equation}\label{eq:relativefull}
 \Pr\left\{\exists h\in\mathcal H:\quad
 kR(h)>4N_k(h)+C[d\log(e+k/d)+v]\right\}\le e^{-v}.
\end{equation}
To see this, suppose there is a witness with $kR(h)>4N_k(h)+z$ for $z\ge8$.
On a second independent sample its mistake count exceeds $2N_k(h)+z/2$
with probability at least $1/2$ by a binomial lower tail. Pool the samples
and repartition them uniformly. A trace with $l$ mistakes satisfying this
imbalance has $l>z/2$ and fewer than $l/3$ mistakes in the first half.
A hypergeometric tail bounds the probability for that trace by $e^{-cl}$.
Taking the union over at most $\Pi(2k)$ traces gives
$2\Pi(2k)e^{-c'z}$ for the original event, proving \eqref{eq:relativefull}.

\paragraph{A vote on marked inputs.}
Consider three independent experiments. In each experiment there are independent
pairs $(X_i,M_i)$, with $M_i$ a bit such that
$\Pr\{M_i=1,X_i\in U\}=\pi_iP(U)$ for all measurable $U$. Suppose
$\sum_i\pi_i\ge m\ge4$ in each experiment. Each returns a fit in
$\mathcal H$ and may use arbitrary auxiliary information from its own
experiment. Let $T_a$ count mistakes of fit $a$ on its marked inputs
and let $h_{\mathrm{maj}}$ be their majority. Then
\begin{equation}\label{eq:markfull}
 \|R(h_{\mathrm{maj}})\|_s
 \le \frac{C}{m}\left(d+s+\sum_{a=1}^3\|T_a\|_s\right).
\end{equation}
With probability at least $1-3e^{-m/8}$, each experiment has at least
$b=\lfloor m/2\rfloor$ marks. Condition on any three mark patterns
satisfying this property. The first $b$ marked inputs in each experiment
are independent draws from $P$, and the experiments remain independent.
Their training errors on these inputs are at most $T_a$. Apply
Lemma~\ref{lem:tolerant} with the integer error bound $k\ge0$ and
tail parameter $v+k$, then sum over $k$. Since $b\ge m/4$, the probability
of
\[
 m R(h_{\mathrm{maj}})>C\big(d+\max_a T_a+v\big)
\]
on the event of enough marks is at most $\sum_{k\ge0}e^{-v-k}$,
after averaging over patterns. For the remaining event the contribution
to the norm of $m R(h_{\mathrm{maj}})$ is at most $m(3e^{-m/8})^{1/s}\le C s$.
The tail estimate and the triangle inequality prove \eqref{eq:markfull}.
These estimates apply to independent experiments conditional on a stage
history as well.

\subsection{Separating two kinds of mistakes on strong rows}

Abbreviate $H=H_x$ and $b_i=b_i(x)$. On strong rows
$\rho_i/u_i=1-e^{-\ell_i}\ge1-1/1024$. Therefore $b_i u_i$ and
$w_i(x)$ differ by at most a constant factor. Split the chosen strong rows
in chronological order at the first crossings of one and two thirds of
their total $b_i u_i$ mass. Since each summand is at most one, the three
block masses are comparable to $AD/x$ by \eqref{eq:stageweightfull}.
Write $m$ for the least of the three masses, which is at least four for
large enough $A$. We first analyze one block.

Keep every disagreement and independently keep an agreement with probability
$u_i$. Let $D_i$ indicate retention. Return a maximizer over $\mathcal H$ of
\[
    \sum_{i:D_i=1} b_i(V_i-1/4)\mathbf 1\{h(X_i)\ne g(X_i)\}.
\]
For the analysis, the conditional probability of retention given $X_i=z$
is $a_i(z)=u_i+(1-u_i)\Pr\{V_i=1\mid X_i=z,g\}$, so
$u_i\le a_i(z)\le2u_i$. Given all inputs and retention indicators, the
retained bits remain independent, with
\[
 \Pr\{V_i=1\mid X_i,D_i=1,g\}
 \begin{cases}
 \le p_i/u_i=e^{-\ell_i}, & X_i\notin E,\\
 =1/(2-u_i)\ge1/2, & X_i\in E .
 \end{cases}
\]
For a candidate $h$, put $F_h=\{h\ne g\}\setminus E$ and
$G_h=E\setminus\{h\ne g\}$. These disjoint sets partition its mistakes.
On $F_h$ the gain in score over $f^\star$ is $b_i(V_i-1/4)$ per retained
row. On $G_h$ the gain is $b_i(1/4-V_i)$. The maximizer $\widehat h$
has nonnegative total gain. Adding $b_i/8$ per mistake to these gains shows
that its weighted error count $W$ on the retained inputs satisfies
\[
 \frac{W}{8}\le
 \underbrace{\sup_{h\in\mathcal H}\sum_{i:D_i=1,\,X_i\in F_h}
       b_i(V_i-1/8)}_{Z_F}
 +\underbrace{\sup_{h\in\mathcal H}\sum_{i:D_i=1,\,X_i\in G_h}
       b_i(3/8-V_i)}_{Z_G}.
\]
Both suprema are nonnegative by the candidate $f^\star$.

\paragraph{Changing a correct prediction.}
For $z=Hb_i/2\le\ell_i/2$ the conditional log moment generating
function of $z(V_i-1/8)$ at parameter one outside $E$ is at most
\[
 -z/8+e^{-\ell_i}(e^z-1)
 \le z(-1/8+e^{-\ell_i/2})\le0 .
\]
This includes $p_i=0$ with $e^{-\infty}=0$. Given inputs and retention,
with $k$ retained rows there are at most $\Pi(k)$ traces. The union bound
gives $Z_F\le 2[\log\Pi(k)+v]/H$ except with probability $e^{-v}$.
Since $b_i\ge1/H$, the mean of $k$ given the stage history is at most
$2\sum_i u_i\le C H m$. Thus $k\le C H m+v$ except with probability
$e^{-v}$. Combine these events and use
$d\log(e+(a+v)/d)\le d\log(e+a/d)+v$ to get
\[
        \|Z_F\|_{s\mid j}\le C[d\log(e+Hm/d)+s]/H .
\]

\paragraph{Failing to correct a mistake.}
Introduce independent auxiliary Bernoulli variables of means $b_i$ and
replace the $b_i$ in $Z_G$ by them to obtain $\widetilde Z_G$. Conditional
on the block data, the supremum of the mean is at most the mean of
the supremum. Hence $\|Z_G\|_{s\mid j}\le\|\widetilde Z_G\|_{s\mid j}$
by Jensen's inequality. Given the inputs, retention indicators and
auxiliary coins, each selected summand $3/8-V_i$ on $E$ has mean at most
$-1/8$ and range of length one. Its exponential moment at parameter
$1/2$ is at most one by Hoeffding's lemma. This time the expected number
of selected retained inputs in $E$ given the stage history is at most
$2r\sum_i b_i u_i\le Cmr$. The same trace bound at parameter $1/2$
therefore gives
\[
                \|Z_G\|_{s\mid j}\le C[d\log(e+mr/d)+s].
\]
The thinning in this paragraph is used only in the proof.

\paragraph{From weighted mistakes to risk.}
For analysis, independently mark each retained row with probability
$b_i u_i/a_i(X_i)$ conditional on the block data. No discarded row is
marked. This yields independent input-mark pairs with
$\pi_i=b_i u_i$ in \eqref{eq:markfull}. Conditional on the data and fit,
the number $T_a$ of marked mistakes has mean at most $W$, since
$b_i u_i/a_i(X_i)\le b_i$. It exceeds $2W+v$ with probability at most
$e^{-v}$. Thus $\|T_a\|_{s\mid j}\le 2\|W\|_{s\mid j}+Cs$. Release
the pointwise majority $g_{j+1}$ of the three fits. Applying
\eqref{eq:markfull} conditional on the stage history gives
\begin{equation}\label{eq:strongmoment}
 \|R(g_{j+1})\|_{s\mid j}\le
 \frac C m\left[D+\frac{d\log(e+Hm/d)}{H}
                     +d\log(e+mr/d)\right].
\end{equation}

\subsection{Comparing representatives on weak rows}

The score in \eqref{eq:weakscore} has a useful interpretation. Conditional on $X_i$ and $g$,
$U_i=(V_i-p_i)/\rho_i$ is unbiased for $\mathbf 1\{X_i\in E\}$. The score coefficient is
$I_i(2U_i-1)$, the gain from changing a prediction under binary loss correction
\citep[Lemma~1]{natarajan}, weighted by $I_i$. Since $\operatorname{Var}(U_i\mid X_i,g)\le
u_i/\rho_i^2=1/I_i$, this weight limits the influence of noisy corrections.

Here $\ell_i<\log 1024$. Since $H=H_x\ge1$,
\[
 I_i=\rho_i(1-e^{-\ell_i})\asymp
       \rho_i\min\{\ell_i,H\}=H w_i(x)
\]
with numerical constants. The selected part has
$S=\sum_i I_i\ge c A(dL_x+s)/x$. Reserve its shortest prefix reaching
$S/2$ in $I_i$ mass. As $I_i\le1$, the prefix has at least $S/2$ inputs,
and the remaining rows have mass $S'\ge S/2-1\ge S/3$ for large enough $A$.

Choose $\eta=x/C_0$ with a large numerical $C_0$ and put
$k=\lceil(d L_\eta+s)/\eta\rceil$. Fixing $C_0$ and then choosing $A$
large ensures $k\le S/2$. Take one representative in $\mathcal H$
for each trace on the first $k$ features in the prefix. These choices
depend only on those features. With $N$ representatives,
\[
        \log(2N)\le C d\log(e+k/d)\le C'(d L_\eta+s).
\]
For the last inequality use $k/d\le 2(L_\eta+s/d)/\eta$.
The representative $h_0$ sharing the trace of $f^\star$ has
$\|R(h_0)\|_{s\mid j}\le C\eta$ by \eqref{eq:relativefull}
and tail integration. Identifying $h_0$ is unnecessary.

On the remaining rows choose the representative maximizing
\[
 Z(h)=\sum_i\frac{\rho_i}{u_i}\big[2(V_i-p_i)-\rho_i\big]
                            \mathbf 1\{h(X_i)\ne g(X_i)\}.
\]
Release this maximizer as $g_{j+1}$. For each representative $h$,
conditional on the prefix and stage history, $Z(f^\star)-Z(h)$ is
a sum of independent terms with total mean $S'R(h)$. Indeed, the
$i$th difference vanishes where $h=f^\star$. On a mistake of $h$ the
indicator difference equals $1$ on $E$ and $-1$ outside $E$, and
the bracket has the corresponding mean $\rho_i$ or $-\rho_i$.
Each difference is bounded in absolute value by three. Its second
moment is at most $5 I_i R(h)$ since the bracket has conditional variance
at most $4u_i$ given the input, and squared conditional mean $\rho_i^2
\le u_i$. Bernstein's inequality and a union bound over the $N$ choices
give, except with conditional probability $e^{-v}$, simultaneously
\[
 |Z(f^\star)-Z(h)-S'R(h)|
             \le S'R(h)/2+C[\log(2N)+v] .
\]
Here the square root in Bernstein's inequality was bounded by half
the mean plus a constant times $\log(2N)+v$. Comparing the maximizer
to $h_0$ on this event yields
$R(g_{j+1})\le 3R(h_0)+C[\log(2N)+v]/S'$.
Integrating the excess over $3R(h_0)$ and averaging over the prefix gives
\begin{equation}\label{eq:weakmoment}
 \|R(g_{j+1})\|_{s\mid j}
 \le C\left(\eta+\frac{d L_\eta+s}{S}\right)\le x/2 .
\end{equation}
The last step follows by first increasing $C_0$ and then $A$, since
$L_\eta=L_x+\log C_0$.

\subsection{From stages to all releases after a prescribed date}

For a numerical $K\ge1$ we claim that every reached stage satisfies
\begin{equation}\label{eq:stageLp}
                     \|R(g_j)\|_s\le Kx_j .
\end{equation}
For the seed this follows by Lemma~\ref{lem:tolerant} with zero mistakes
and tail integration when $n\ge3$, and from $R\le1$ when $n<3$.
Fix $K$ to cover this initial bound. A weak update preserves
\eqref{eq:stageLp} by \eqref{eq:weakmoment}. For a strong update take
the $L_s$ norm over the histories in \eqref{eq:strongmoment}. For any
nonnegative random variable $Y$ and constant $a>0$,
\[
       \|\log(e+aY)\|_s\le\log(e+a\|Y\|_s)+1 .
\]
For $\|Y\|_s>0$ the excess over the constant logarithm is bounded by
$Y/\|Y\|_s$, and the zero case is immediate. As $m\asymp AD/x$ is
deterministic and $\|r\|_s\le Kx$ by induction,
\[
 d\|\log(e+mr/d)\|_s\le C D[1+\log(e+AK)] .
\]
In fact $\log(e+CAKD/d)\le\log(e+CAK)+\log(D/d)$ and
$d\log(D/d)\le D$. For the other term set $z=HD/d=L_x+s/d\ge1$.
Then $Hm/d\le CAz/x$, so
$\log(e+Hm/d)\le\log(e+CA)+\log z+\log(1/x)$.
Using $d/H=D/z$ gives
\[
             \frac dH\log(e+Hm/d)\le C D[1+\log(e+A)] .
\]
Consequently
$\|R(g_{j+1})\|_s\le Cx[1+\log(e+AK)]/A\le Kx/2$
for a sufficiently large fixed $A$. This proves \eqref{eq:stageLp}.

Fix a deterministic generation $t$ and let $j$ index its current release,
$f_t=g_j$. Since the schedule is deterministic, so is $j$. The future
releases are a subset of the classifiers from this and later reached stages.
The triangle inequality and \eqref{eq:stageLp} yield
\begin{equation}\label{eq:futureLp}
  \left\|\sup_{a\ge t}R(f_a)\right\|_s
       \le\sum_{k\ge j:\,k\ \mathrm{reached}}\|R(g_k)\|_s
       \le 2K x_j .
\end{equation}
Finite truncation and monotone convergence justify this argument for
infinitely many stages. Repetitions of a classifier while waiting add
nothing to the supremum.

It remains to relate $x_j$ to the budget at the desired accuracy.
If $x_j>\epsilon/(2eK)$, every $k\le j$ satisfies
$H_{x_k}\le H_\epsilon+\log(2eK)$. As $H_\epsilon\ge1$, this gives
$w_i(\epsilon)\le[1+\log(2eK)]w_i(x_k)$ for all rows of stage $k$.
Each completed stage has total weight at its own scale at most $(A+1)D/x_k$,
and the same bound holds for the current incomplete stage. Hence
\[
 B_t(\epsilon)
 \le n+2(A+1)[1+\log(2eK)]D/x_j
 < C_*D/\epsilon ,
\]
for a numerical $C_*$, using $n\le D/x_j$. Thus
$B_t(\epsilon)\ge C_*D/\epsilon$ implies
$\|\sup_{a\ge t}R(f_a)\|_s\le\epsilon/e$ by \eqref{eq:futureLp}.
Markov's inequality gives failure probability at most $e^{-s}\le\delta$.

\section{The confidence terms in the lower bound}\label{app:confidence}

We complete the proof of Theorem~\ref{thm:main} from Section~\ref{sec:lower}. Recall that
$s=\lceil\log(1/\delta)\rceil$, $D=d+s$, $H=H_\eps$, $L=L_\eps$ and $B=B_t(\eps)\le cD/\eps$.
Count seed examples as rows with $\rho_i=1$, and ignore rows with $\rho_i=0$.

\paragraph{The contribution of confidence.}
Suppose $d<s\le dL$. Use the same $d$ groups of $K=\lfloor1/(8\eps)\rfloor$ points with one
independent positive in each. A typical sample might already reveal many positives. We
instead condition on an event whose probability still exceeds the desired failure probability
by a sufficient factor. Call a row saturated if $\ell_i\ge H$, including all seed rows. Let
$\mathcal A$ be the event that none of these rows receives a genuine positive label. Its
probability is the same for every target,
\[
 \Pr(\mathcal A)=\prod_{i\ {\mathrm{saturated}}}(1-\rho_i/K)
 \ge e^{-2B/K}\ge e^{-s/8}.
\]
The last inequality uses $D<2s$ and sufficiently small $c$. The prior stays uniform. Given
the target, conditioning preserves independence of the primitive draws across rows because
$\mathcal A$ factors by row.

On a saturated row reveal the source. Its conditional chance of being genuine is
$\rho_i(1-1/K)/(1-\rho_i/K)\le\rho_i$. A synthetic row has unchanged input law. A genuine one
now gives a uniformly chosen group and a uniformly chosen negative position within it.
Compare with a reference that draws uniformly from all $K$ positions in the group of
interest, reporting zero, and leaves the other groups unchanged. The information is at most
$\rho_i\log(K/(K-1))/d\le2\rho_i/(dK)$.
On unsaturated rows the one-row bound $2\rho_i\ell_i/(dK)$ of Section~\ref{sec:lower} holds
at every history, including after conditioning. The total is at most $2HB/(dK)\le Cc\log K$,
using $HD=dL+s\le2dL$. Decoding each group to the closest singleton as in
Section~\ref{sec:lower} gives failure at least $1/3$ conditional on $\mathcal A$. Thus
failure is at least $e^{-s/8}/3>\delta$.

\paragraph{Testing two targets at high confidence.}
If $s>dL$, then $H<2$ and $I_i\le 2w_i(\eps)$. Give a point in group one mass $2\eps$ and the
anchor the rest. Move only that group's positive between this point and a null point. Here
the Hellinger affinity loss at the variable input is at most
\[
 \frac{\rho_i^2}{2}\left(\frac{1}{u_i}+\frac{1}{1-p_i}\right)\le I_i
\]
by taking differences of square roots and using $u_i\le1-p_i$. Thus at every common history
conditional affinity is at least $1-2\eps I_i$. Integrating from the last observation
backwards bounds transcript affinity below by $\prod_i(1-2\eps I_i)\ge e^{-8\eps B}$.
Equal-prior testing error is at least one quarter the squared affinity, hence at least
$e^{-16\eps B}/4>\delta$ for small $c$. An incorrect bit costs $2\eps$.

Averaging fixes a target in each case. To obtain the source-visible converse, use
\eqref{eq:entropy} alone for $s\le d$, treat all rows as saturated for $d<s\le dL$, and bound
one minus affinity on a variable input by $\rho_i$ in the final case. These arguments
tolerate revealing the potential synthetic draw along with the source, since it carries no
further target information given the history and input.

\section{Genuine labels arriving at arbitrary times}\label{sec:clock}
Suppose $q_i=0$ on all rows. The source may choose $A_i$ using everything before $X_i$,
including the current classifier and the hidden past. The next $X_i$ still has conditional
law $P$.

We prove Theorem~\ref{thm:adaptive}, writing $Y_k=\sup_{t:G_t\ge k}R(f_t)$.
The choice $p=1$ gives an expectation guarantee. Taking $p=\lceil\log(1/\delta)\rceil$ gives
a $1-\delta$ guarantee by Markov's inequality with an additional factor $e$. We also prove
almost-sure consistency on $\{G_t\to\infty\}$. For a deterministic placement the first choice
gives $\mathbb E\sup_{u\ge t}R(f_u)\le C d/(n+G_t)$.

The theorem concerns all generations after one prescribed count. Appendix~\ref{sec:uniform}
treats a single event with the correct denominator at every generation.

\paragraph{Connection to positive-unlabeled learning.}
Fix $g$ and take an independent source with constant genuine share $\rho$. The hidden class
label is $E_i=\mathbf 1\{g(X_i)\ne\opt(X_i)\}$ and the observed disagreement is $V_i=A_i
E_i$. This is the single-sample positive-unlabeled model with selection probability $\rho$
\citep{coudray}. Its positive class has mass $R(g)$, which can change with each update of
$g$. \citet[Lemma~14]{amin} use the positive-unlabeled bound restated by
\citet[Corollary~6]{mansouri} in their recursive learning analysis. With $p_i>0$, even a
negative point can produce a positive observation, so the correction constraints below would
no longer be valid.

\paragraph{Selection by input.}
We prove a more general result. Let the joint law of $(A_i,X_i)$ given the past have feature
marginal $P$. Whenever the conditional probability of $A_i=1$ is positive, assume the
conditional feature law $D_i$ given the past and $A_i=1$ satisfies
\begin{equation}\label{eq:coverage}
       a P\le D_i\le b_0P,\qquad 0<a\le1\le b_0<\infty.
\end{equation}
Inequalities are on all measurable sets. For example, one topic might be twice as likely to
receive a genuine label as another. The theorem holds with a constant depending on $a,b_0$
and a learner using their ratio. Sources chosen before the input have $a=b_0=1$. Sharp
dependence on the coverage constants is open.

\paragraph{Algorithm.}
Train the initial classifier by majority of consistent fits on three disjoint seed blocks of
size $\lfloor n/3\rfloor$. For $n<3$ take any classifier. Set $s=8p$, $\eta=a/b_0$, and
$K=\lceil A(d+s)/\eta\rceil$ for a sufficiently large universal $A$. Keep the current
classifier $g$ fixed for both steps.
\begin{enumerate}
\item Keep the inputs of the first $K$ disagreements $\widetilde Y_i\ne g(X_i)$. These are the correction constraints.
\item Starting on the next row, collect all inputs until another $K$ disagreements have
appeared. Let $M$ be the length of this second part, including its final row. Let $m$ be the
largest power of two with $3m\le M$. On each of three disjoint consecutive blocks of $m$
inputs, minimize
\[
      \sum_{x\text{ in block}}\mathbf1\{h(x)\ne g(x)\}
\]
over $h\in\mathcal H$ correcting every first-part constraint. Count repetitions. Publish the
majority at the end of the generation containing the last trigger. Ignore the unused suffix
of that generation.
\end{enumerate}
Restart after each publication. During either wait keep releasing $g$. Each seed fit uses
only its own block. Each subsequent fit uses only its own block, $g$ and the first set of
constraints, with a fixed measurable tie rule. In particular the rule does not use $M$ beyond
the choice of $m$, or the labels from the second wait. The second set of disagreements
determines how many fresh features to use. This separation allows the source to observe past
inputs.

\subsection{Why the two waits give a contraction}
First suppose that after a finite deterministic horizon every source is genuine. This ensures
a phase with positive risk eventually finishes. Bounds are independent of that horizon. Write
$\mathcal F_j$ for the history starting phase $j$, $r=R(g)$ for its initial risk and $r'$ for
the next risk. Write $H$ for the number of genuine rows through both triggers, excluding the
discarded suffix. If $r=0$ the classifier is perfect forever.

\begin{lemma}[Phase estimates]\statementlabel{lem:phase}
Conditional on a start with $r>0$,
\[
  \|r'\|_{s\mid\mathcal F_j}\le r/16,\qquad
  \|H\|_{s\mid\mathcal F_j}\le C K/(ar).
\]
\end{lemma}
\begin{proof}
Let $E=\{g\ne f^\star\}$, $Q=P(\cdot\mid E)$ and $C_h=\{h\ne g\}$. Each genuine record hits
$E$ with probability at least $ar$, conditional on its history and being genuine. Averaging
over the intervening history preserves this at the next genuine visit. Thus $H$ is dominated
by the waiting time for $2K$ successes in independent Bernoulli trials of parameter $ar$. The
coupling uses fresh uniforms at successive visits. For $u\ge1$, a binomial lower tail gives
\[
       \Pr\{H>C(K+u)/(ar)\mid\mathcal F_j\}\le e^{-u}.
\]
Integration and $s\le K$ give the second bound.

At a disagreement, the input law dominates $\eta Q$ since
$D_i(C\cap E)/D_i(E)\ge (a/b_0)Q(C)$. This inequality survives averaging over the next
disagreement time. Each successive correction can therefore be generated with independent
probability $\eta$ from $Q$, otherwise from a residual law depending on the past. The learner
need not identify these draws. Their count among the first $K$ constraints is at least $\eta
K/2$ except with probability $e^{-c\eta K}$. Use an independent infinite sequence of
$Q$-draws to generate the uniform component.

For a VC-$d$ class of sets and $l$ i.i.d.\ samples of law $D$ with count function $N$, with
probability at least $1-Ce^{-v}$, $v\ge1$, simultaneously
\begin{equation}\label{eq:relative}
 \begin{split}
 lD(B)&\le4N(B)+C[d\log(e+l/d)+v],\\
 N(B)&\le4lD(B)+C[d\log(e+l/d)+v].
 \end{split}
\end{equation}
Indeed, a violation of the first inequality by a slack $z\ge8$ implies with probability at
least $1/2$ that a ghost count exceeds $2N+z/2$, by a binomial lower tail. For the second,
Markov's inequality gives $N>2N'+z$ with probability at least $1/2$. Conditional on the pool,
either imbalance requires a trace of size at least $z/2$ with at most a third in one half. A
hypergeometric tail and Sauer's lemma give $C\exp(Cd\log(e+l/d)-cz)$.

For feasible hypotheses put $Z=\sup_h Q(E\setminus C_h)$. Taking disagreement with a fixed
classifier and intersecting with a fixed set do not increase the trace bound. Apply
\eqref{eq:relative} on the first $\lfloor\eta K/2\rfloor$ uniform-component draws. Use a
union bound for too few such draws and integrate to get
\begin{equation}\label{eq:zbound}
 \|Z\|_{s\mid\mathcal F_j}
 \le C\,\frac{d\log(e+\eta K/d)+s}{\eta K}+e^{-c\eta K/s}.
\end{equation}

Condition on the entire first part. Every deterministic prefix of the second part's infinite
continuation consists of independent $P$-inputs. The time $M$ may depend on them. For each
dyadic $m$ define a hypothetical majority on the first $3m$ inputs with the frozen
constraints, even if the phase ends earlier. Write its risk as $R_m$. The actual subsequent
feature sequence suffices since conditional feature marginals stay equal to $P$ after each
update.

For each fit, $f^\star$ is feasible. The count in $C_h\setminus E$ is at most the count in
$E\setminus C_h$, so the total training error against $f^\star$ is at most twice the latter.
Given the number $J_m$ of samples in $E$, apply the second bound in \eqref{eq:relative} there
with law $Q$. Since $J_m\le 2mr+Cv$ except with probability $e^{-v}$, all three training
error counts are bounded by
\[
 C\{mr Z+d\log(e+mr/d)+v\}
\]
except with probability $Ce^{-v}$. Here $d\log(e+(2mr+Cv)/d)\le C[d\log(e+mr/d)+v]$.
Lemma~\ref{lem:tolerant} applies conditional on the first part, where the three experiments
are independent. Integration gives
\begin{equation}\label{eq:dyadic}
 \|(R_m-CrZ)_+\|_{2s\mid\text{first part}}\le
         C\,[d\log(e+mr/d)+s]/m .
\end{equation}

To select the random prefix, notice that a disagreement is possible only at an input in $E$.
If the chosen size equals $m$, then $M<6m$ and at least $K$ of the first $6m$ features hit
$E$. Even conditional on the first part this probability is at most $\min\{1,(6emr/K)^K\}$.
Cauchy--Schwarz in \eqref{eq:dyadic} bounds the conditional $L_s$ norm of the selected
positive part by
\[
 C\sum_{m=1,2,4,\dots}\frac{d\log(e+mr/d)+s}{m}
                    \min\{1,(6emr/K)^{K/(2s)}\}
 \le C r\,\frac{d\log(e+K/d)+s}{K}.
\]
For $m\ge K/(6er)$ sum a geometric series with a logarithm growing at most linearly in the
dyadic index. Below this cutoff the logarithm is bounded by $\log(e+K/d)$ and $K/(2s)\ge2$.
This proof avoids conditioning the feature law on a data-dependent duration. Combining with
\eqref{eq:zbound} proves contraction since $\log(e+x)/x$ tends to zero and $A$ can be chosen
universally large.
\end{proof}

\subsection{From one update to the worst future release}
\begin{proof}(Theorem~\ref{thm:adaptive})\enspace
Let $r_j$ be the risk in phase $j$ and $L_j$ its total genuine count including discarded
rows, so $L_j\le H_j+n$. After perfect prediction set all subsequent risks and lengths to
zero in the accounting below. The seed satisfies $\|r_0\|_s\le C(d+s)/n$ by
Lemma~\ref{lem:tolerant}. The variables $r_j^s$ are a nonnegative supermartingale with
conditional contraction factor $16^{-s}$.

Fix $0<z\le1$. Charge a phase's full length if its own or some later risk exceeds $z$. Write
\[
        T_z=\sum_{j\ge0}L_j\mathbf1\{\sup_{i\ge j}r_i>z\},
        \qquad D=K/a .
\]
If a release at genuine count at least $k$ has risk greater than $z$, then $T_z\ge k$. We
show $\|T_z\|_{2p}\le C D/z$. This handles selection of a bad phase by the process itself.

For $h=2^{-\ell}$, $\ell=1,2,\ldots$, let $\tau$ be the first phase with $h<r_\tau\le2h$. By the maximal inequality,
\[
 \Pr(\tau<\infty)\le\min\{1,(C D/(nh))^s\}.
\]
Given a finite entrance and its history, consider $j=\tau+l$ with $l\ge0$. The probability
that $j$ is both in the band and charged is at most
\[
 \min\{1,(2\cdot16^{-l})^s,(2h\cdot16^{-l}/z)^s\}.
\]
The second bound follows by iterating the conditional moment estimate. For the third, apply
the supermartingale maximal inequality from $j$ on and average back to $\tau$. On restricting
the length to the band, its conditional $L_{4p}$ norm given the entrance history is at most
$C(n+D/h)$ by Lemma~\ref{lem:phase} and the tower property. H\"older's inequality multiplies
this by the displayed probability to power $1/(4p)$. Removing the conditioning contributes
$\Pr(\tau<\infty)^{1/(2p)}$. Summing over $l$ by Minkowski, the total charge in the band has
$L_{2p}$ norm at most
\[
 C(n+D/h)\min\{1,(C D/(nh))^4\}\min\{1,(h/z)^2\}
 \le C'\frac{D}{h}\min\{1,(h/z)^2\}.
\]
Sum separately above and below $z$ to get $C D/z$. Finite truncations justify every infinite
sum by monotone convergence.

For $k>0$, $\Pr(Y_k>z)\le\min\{1,(CD/(kz))^{2p}\}$. Integrating gives $\|Y_k\|_p\le C D/k$.
Also $\|\sup_j r_j\|_p\le\sum_j\|r_j\|_p\le C(d+s)/n$. Combine the two estimates. For any
finite prefix we may continue with all genuine rows. Passing to increasing prefixes gives the
claim without the continuation assumption. Finally $Y_k$ decreases to zero almost surely by
the expectation bound, proving consistency on the stated event.
\end{proof}

\paragraph{Consequences and limits.}
When the source path is exogenous, condition on it. Independent source bits with means $\rho_i$ then give
\[
 \mathbb E\sup_{u\ge t}R(f_u)\le
 \frac{Cd}{n+\sum_{i\le nt}\rho_i}.
\]
Indeed $\mathbb E[(n+G_t)^{-1}]$ is the integral over $[0,1]$ of
$x^{n-1}\prod_i(1-\rho_i+\rho_i x)$, at most $2/(n+\sum_i\rho_i)$ by $1-y\le e^{-y}$ and the
trivial bound one. Thus the usual fixed-fraction rate of \citet{iseulaxa} follows. For
$\rho_t=1/[(t+1)\log(e(t+1))]$ per generation the genuine mass grows only as $n\log\log t$,
yet learning continues.

For the dimension term, use the rare points of \citet[Proposition~5]{iseulaxa} with a fixed
count of genuine labels. Even with sources revealed, take $d$ points with independent target
bits, each of mass $1/(2\max\{d,n+k\})$, and a fixed-label anchor with the remaining mass.
Place $k$ genuine rows at the beginning and use only copies afterward. At a release after
these rows a point without a genuine visit, an event of probability at least $1/2$, retains a
fair target bit. The expected risk is at least $\min\{1,d/(n+k)\}/8$. For the $p$ term take a
single fair bit of mass $x=\min\{1/2,p/(2(n+k))\}$. It is missed with probability
$(1-x)^{n+k}\ge e^{-p}$. For one of the two targets the terminal $L_p$ norm of the risk is at
least $x(e^{-p}/2)^{1/p}\ge x/(2e)$. Combining the two examples by taking the larger lower
bound proves sharpness in Theorem~\ref{thm:adaptive}.

For the fixed-confidence dimension term, give each variable point mass $8\epsilon/d$ for
$\epsilon\le1/16$. If $(n+k)\epsilon\le d/32$, the expected fraction of wrong bits is at
least $3/8$. The probability this fraction exceeds $1/8$ is at least $2/7$. A single variable
point of mass $2\epsilon$ gives testing error at least $(1-2\epsilon)^{n+k}/2$, proving the
confidence term. Unused zero-mass points can extend the dimension. Copies and subsequent
inputs can be simulated from the genuine observations and private randomness in these
experiments.

If selection by input is unrestricted, even a diverging count can be useless. Take two
equiprobable inputs, one with a fixed label and the other with an unknown bit. After the seed
always copy on the latter and always use a genuine row on the former. A seed missing the
latter has probability $2^{-n}$ and leaves expected risk at least $1/4$ under the uniform
prior on the unknown bit on that event. The genuine count diverges almost surely.

\section{A bound for the entire learning curve}\label{sec:uniform}
\begin{theorem}[Simultaneous releases]\statementlabel{thm:uniform}
For $0<\delta\le1/2$ there is a rule such that with probability at least $1-\delta$, every
completed update reduces risk by a factor of at least four, and at every $t\ge0$
\[
 R(f_t)\le C_{a,b_0}
 \frac{d+\log(1/\delta)+\log\log(e+G_t/n)}{n+G_t}.
\]
On this event waiting preserves risk. The schedule of thresholds differs from that of Theorem~\ref{thm:adaptive}.
\end{theorem}
\begin{proof}
In phase $j$ take $p_j=\lceil\log(20(j+1)^2/\delta)\rceil$ in the algorithm. The conditional
moment and waiting bounds, Markov's inequality, the clean seed bound and a union bound give,
except with probability $\delta$, $nr_0\le C(d+p_0)$ and for all active phases
\[
 r_{j+1}\le r_j/4,\qquad r_j H_j\le C_{a,b_0}(d+p_j).
\]
For the wait use the moment estimate with a factor $e$. For the seed use
Lemma~\ref{lem:tolerant} with $v=p_0$. Use all-genuine continuation for finite prefixes as
above. A release in phase $j$ has $n+G_t\le(j+1)n+\sum_{i\le j}H_i$ if $r_j>0$.
Multiplication by $r_j$ and geometric summation give $(n+G_t)r_j\le C_{a,b_0}(d+p_j)$. If
$j\le\log_4(1+G_t/n)$ this suffices. Otherwise $(n+G_t)r_j\le n r_0$ by contraction.
\end{proof}

The next argument uses sequential testing as in \citet{duchi}. Missing a nested interval
hides a bit of the target without a finite KL requirement between distinct thresholds.

\begin{theorem}[Why a logarithm of a logarithm appears]\statementlabel{thm:lil}
Fix any batch and seed size $n\ge1$. For any learner there is a fixed threshold on uniform
$[0,1]$ such that with every label genuine,
\[
 \limsup_{t\to\infty}\frac{n(1+t)R(f_t)}{\log\log(e^e+t)}>c
 \quad\text{almost surely}.
\]
Even at a single deterministic large deadline $T$, a source rule responding to past observations can force
$\Pr\{(n+G_T)R(f_T)\ge c\log\log T\}\ge1/3$
for some threshold, with source revelation allowed.
\end{theorem}
\begin{proof}
Let $I_1=[0,1/n]$, $\ell_j=1/[n(j!)^3]$. Given $I_j$ of length $\ell_j$, a fair independent
bit chooses its leftmost or rightmost subinterval $I_{j+1}$ of length $\ell_{j+1}$. Let
$\theta$ be the intersection point and label $x$ by $\mathbf1\{x\le\theta\}$. On the middle
half of $I_j$ the correct bit is the $j$th choice, assigning one to the right child. Set
$m_j=n\lfloor(j!)^3\log j/4\rfloor$ for $j\ge2$ and $m_1=n$. These sample sizes include the
seed. Test at generation $m_j/n-1$, using $j\ge3$.

Old inputs through $m_{j-1}$ hit $I_j$ with probability at most $m_{j-1}\ell_j=O(\log
j/j^3)$, summable. Reveal the earlier bits, private coins and old inputs. The next
$m_j-m_{j-1}$ inputs avoid $I_j$ with conditional probability at least $\exp(-2m_j\ell_j)\ge
j^{-1/2}$. On avoidance, simulate the classifier at sample size $m_j$ with labels given by
the left endpoint of $I_j$. The simulation uses no bit $j$. Its majority prediction on the
middle half guesses that bit incorrectly with conditional probability $1/2$. These events are
measurable after revealing bit $j$ and the new inputs. By iterating the conditional failure
probabilities, the chance of no such event from index $l$ to $L$ is at most
$\prod_{j=l}^L(1-j^{-1/2}/2)$, tending to zero. Eventually the old inputs also avoid the
interval almost surely. Then the simulated and actual histories agree, and the risk is at
least $\ell_j/4$ infinitely often. Since $\log\log(m_j/n)\sim\log j$, Fubini fixes a
deterministic target with the claimed property.

For the second statement choose $J$ maximal with $m_J\le n(T+1)$. Use genuine labels until
the following test first succeeds at an index $\lceil J/2\rceil\le j\le J$. Require an
observed input in the middle half of each ancestor $I_i$, $i<j$, so all ancestor bits can be
decoded from genuine labels in order. Require no input through $m_j$ in $I_j$. After success
use copies through the deadline. The decision uses only past data. Couple to an all-genuine
run until the switch. The probability of a missing ancestor witness at a given $j$ is at most
$j\exp(-m_j\ell_{j-1}/2)$. Its sum over the test range tends to zero. The old-hit
probabilities also have vanishing sum there. The conditional avoidance calculation gives
success somewhere with probability $1-o(1)$. On the first success at $j$, the choice of that
index and all available data depend only on ancestor bits, inputs and private coins. The
hidden bit $j$ remains fair even after all later copies. Thus risk is at least $\ell_j/4$
with probability at least $(1-o(1))/2$ and $n+G_T=m_j$ there. As $\log j\asymp\log\log T$,
averaging fixes one threshold. The source can revert to genuine labels after $T$.
\end{proof}

These statements explain why conditioning on a realized count chosen by the source can bias
an estimate. Even $\mathbb E R(f_T)\lesssim\mathbb E[1/(1+G_T)]$ can fail. For $n=1$, give
the first $k$ labels genuinely, including the seed, on two equiprobable inputs with one
unknown bit. If these labels missed that bit, supply only copies thereafter. Otherwise keep
supplying genuine labels. The prior mean risk is at least $2^{-k}/4$ while the proposed
comparator is bounded by $2^{-k}/k+1/(1+T)$. Take $T\gg k2^k$.

\section{Learning without the schedule at a fixed horizon}
\label{sec:pilot-tournament}

We first prove the mixed-data guarantee used in Theorem~\ref{thm:hidden}. For this proof
there is one clean seed, one new observation per release, and no
record of the generator's sampled output. The truth $f^\star$ belongs to
a binary class $\mathcal H$ of VC dimension $d\ge1$. The inputs are
independent with common law $P_X$. Write $R(h)=P_X(h\ne f^\star)$.
The source probabilities $\rho_i\in[0,1]$ are deterministic. Conditional on
the past, sources and flips are sampled independently of each other and
of the new input, with genuine probability $\rho_i$ and known flip
probability $0<q\le1/2$. Classifiers and set selections are assumed
measurable. Use signs in $\{-1,1\}$ throughout this section. The block symbols $A_j,B_j$
below denote index sets, and $V_j(h,h^\prime)$ is a comparison score.

\begin{theorem}[Learning with estimated weights]
\statementlabel{thm:pilot-tournament}
Let $S_T=\sum_{i=1}^T\rho_i^2$ and $J=\log(eT)$. There is a single
release policy depending on $\mathcal H$ and $q$ such that for every
nonincreasing schedule, each $T\ge1$, and $0<\epsilon,\delta\le1/2$,
\[
 V=\frac{d\log(e/\epsilon)+\log(1/\delta)}{\epsilon},
 \qquad
 S_T\ge C_q\bigl(V+\sqrt{JV}\bigr)
 \quad\Longrightarrow\quad
 \Pr\{R(f_T)>\epsilon\}\le\delta .
\]
The policy uses none of $T,\epsilon,\delta$ in advance.
The probability statement concerns each prescribed release.
\end{theorem}

The difficulty is deciding how much weight to put on a batch of labels.
Within each time block, a preliminary sample measures how strongly the
observations agree with each of two competing classifiers. Their combined
strength weights the comparison on fresh rows. Even when one of the two
classifiers is poor, a good competitor supplies enough weight.

\paragraph{A score with a predictable sign.}
Put $\beta=1-2q$, $\kappa=(1-\beta)/(1+\beta)>0$. For the classifier
$g_i$ deployed before row $i$, define
\[
 U_i=\frac{\widetilde Y_i-\beta g_i(X_i)}{1+\beta}\in[-1,1].
\]
With $\mathcal F_{i-1}$ denoting the history before row $i$,
\begin{equation}
 \mathbb E[U_i f^\star(X_i)\mid X_i,\mathcal F_{i-1}]
 =\rho_i\frac{1-\beta g_i(X_i)f^\star(X_i)}{1+\beta}
 \in[\kappa\rho_i,\rho_i].
 \label{eq:pilot-drift}
\end{equation}
The same formula holds on scoring rows after conditioning on all inputs
at any disjoint, deterministic set of reserved indices. These extra inputs are independent of
the fresh input and coins on each scoring row. At any scoring row the past may already
contain some of the reserved inputs.
The policy always uses the classifier actually deployed on each row.

\subsection{Candidate sets and comparisons}

Reserve $N$ features for measuring disagreement, with empirical
distribution $P_N$. Write $D(h,h')=P_X(h\ne h')$ and
$\widehat D(h,h')=P_N(h\ne h')$. For every dyadic $r=2^{-s}$, $s\ge1$,
take a maximal collection $\mathcal C_r\subseteq\mathcal H$ whose distinct
members have $\widehat D>\eta_r$, where $\eta_r=\kappa r/4096$.
Use a fixed rule depending only on the reserved features. Only finitely
many scales will be needed at a release.

We use two elementary VC facts.
\begin{align}
 \log |\mathcal C_r|&\le C_q d\log(e/r),\label{eq:pilot-pack}\\
 |\widehat D(h,h')-D(h,h')|&\le D(h,h')/8+\tau
       \quad(h,h'\in\mathcal H).
 \label{eq:pilot-distance}
\end{align}
The second holds with probability at least $1-\zeta$ when
$0<\tau,\zeta<1$ and $N\tau\ge C[d\log(e/\tau)+\log(1/\zeta)]$.

For \eqref{eq:pilot-pack}, if $B=|\mathcal C_r|\ge2$, sample
$m=\lceil3\log(B)/\eta_r\rceil$ coordinates with replacement from the
reserved features. The probability of any pair having identical traces
is at most $B^2 e^{-m\eta_r}/2<1$. Consequently $B$ is no larger than
the maximum trace count on $m$ inputs. If $m<d$, $B\le2^d$. Otherwise
Sauer's lemma gives $x=(\log B)/d\le\log(C x/\eta_r)$, implying
\eqref{eq:pilot-pack} since $\log x\le x/2$.

For \eqref{eq:pilot-distance}, take a second independent sample of size
$N$. For a violating disagreement set of mass $p$ and first estimate
$\widehat p$, the second estimate $\widehat p'$ is within
$(p/8+\tau)/2$ of $p$ with conditional probability at least $1/2$ by
Chebyshev's inequality when $N\tau$ is sufficiently large. On this event
$|\widehat p-\widehat p'|\ge c(\widehat p+\widehat p'+\tau)$.
Condition on the pooled observations and repartition them uniformly.
For a trace of size $u>0$, the number $Z$ placed in the first half has
hypergeometric mean $u/2$. The event requires
$|2Z-u|\ge c(u+N\tau)$, of probability at most
$2\exp[-c'(u+N\tau)^2/u]\le2e^{-c'N\tau}$ by the sampling-without-replacement
Hoeffding inequality. The empty trace cannot violate the bound.
There are at most $(2eN/d)^{2d}$ traces for $2N\ge d$.
A union bound and the factor two for the second sample prove
\eqref{eq:pilot-distance}, since $2d\log(2eN/d)$ is bounded by
$C d\log(e/\tau)+c'N\tau/2$.

Fix a target scale $u$ solely for analysis. On
\eqref{eq:pilot-distance} with $\tau=\eta_u$, each $r\ge u$ has a
representative $h_r\in\mathcal C_r$ with
$R(h_r)\le\kappa r/1024$. Indeed, maximality covers $f^\star$ to empirical
distance $\eta_r$, and the relative bound converts this to true distance
at most $16\eta_r/7$. For $h\in\mathcal C_r$ with
$\Delta=D(h_r,h)\ge r/32$, \eqref{eq:pilot-drift} implies
\begin{align}
 \mathbb E[U_i h_r(X_i)\mid\mathcal F_{i-1}]
     &\ge \kappa\rho_i/2,\nonumber\\
 \mathbb E\left[U_i\frac{h_r(X_i)-h(X_i)}{2}
                 \,\middle|\,\mathcal F_{i-1}\right]
     &\ge \kappa\rho_i\Delta/2 .
 \label{eq:pilot-pair}
\end{align}
Here and below the filtration on scoring rows includes the reserved
features. For the second bound the contribution is at least
$\rho_i[\kappa\Delta-(1+\kappa)R(h_r)]$. The absolute conditional
mean in the first line is at most $\rho_i$ for any classifier.

\paragraph{From comparisons to a classifier.}
At a given scale $r$, give each pair an antisymmetric score, with the
positive side winning and a fixed tie rule. Return a member $\widehat h_r$
minimizing the maximum empirical distance to a member that defeats it,
taking the empty maximum as zero. If $h_r$ beats every competitor at
true distance at least $r/32$, its maximum empirical distance to a
winner is below $r/16$ by \eqref{eq:pilot-distance}. Any member at
true distance at least $r/8$ from $h_r$ loses to $h_r$ at empirical
distance exceeding $r/16$. Thus $R(\widehat h_r)<r/6$.

At a release computed from $M$ rows, use
$s=1,\ldots,\lceil\log_2(2M)\rceil$. Choose the largest $s$ for which
$\widehat h_{2^{-s}}$ has empirical distance at most $r'/2$ to
$\widehat h_{r'}$ at every coarser scale $r'>2^{-s}$. If all scales
$r\ge u$ succeeded, $u$ is admissible since the true distances to
coarser estimates are at most $r'/4$. The selected classifier is either
$\widehat h_u$ or within empirical distance $u/2$ of it. Its risk is at most
\[
 u/6+(8/7)(u/2+\eta_u)<u .
\]
This selection argument uses the same reserved features for packing
and distance estimation. The uniform event \eqref{eq:pilot-distance}
justifies both uses.

\subsection{Estimating comparison weights from fresh data}

\begin{proof}(Theorem~\ref{thm:pilot-tournament})\enspace
Start from any classifier fitted to the seed and update at $M=4^L$,
$L\ge1$. At all intermediate releases retain the current classifier.
Ignore mixed row one. For $1\le j\le L$, partition
$(4^{j-1},4^j]$ into consecutive thirds of size $m_j=4^{j-1}$.
Reserve the features of the first third. The next two thirds,
$A_j$ and $B_j$, are the pilot and test sets. Thus $N=(M-1)/3$.
For a pair $h,h'$ let
\begin{align*}
 Z_j(h)&=m_j^{-1/2}\sum_{i\in A_j}U_i h(X_i),&
 W_j&=|Z_j(h)|+|Z_j(h')|,\\
 V_j(h,h')&=m_j^{-1/2}\sum_{i\in B_j} U_i\frac{h(X_i)-h'(X_i)}{2},&
 \text{score}(h,h')&=\sum_{j=1}^L W_j V_j(h,h').
\end{align*}
The weights are measurable before the test rows of their block in the filtration enlarged by
the reserved features. The rule evaluates the scores retrospectively at the release date. Let
\[
 b_j=\sqrt{m_j}\rho_{4^j},\qquad
 a_j=\sqrt{m_j}\rho_{4^{j-1}+1},\qquad A=\sum_{j=1}^L b_j^2 .
\]
Monotonicity gives $a_1\le1$, $a_j\le2b_{j-1}$ for $j\ge2$ and
\begin{equation}
 A\le S_M\le1+3\sum_{j=1}^L a_j^2\le4+12A.
 \label{eq:pilot-energy}
\end{equation}

Fix $r\ge u$ and a pair $(h_r,h)$ as in \eqref{eq:pilot-pair}.
Condition on the reserved features satisfying the distance event.
Let $M_j(h)$ denote $Z_j(h)$ minus the sum of its rowwise predictable
conditional means, with the same normalization. Conditional Hoeffding
bounds yield $\mathbb E[\exp(t M_j(h))\mid\mathcal F_{\min A_j-1}]
\le\exp(t^2/2)$ for all real $t$. In particular
$\mathbb E[\exp(M_j(h)^2/4)\mid\mathcal F_{\min A_j-1}]\le3$
by tail integration. For $v\ge1$, except with probability $3e^{-v}$,
\begin{align}
 \sum_j b_j W_j
    &\ge \sum_j b_j Z_j(h_r)
     \ge \kappa A/2-\sqrt{2Av},\nonumber\\
 \sum_j W_j^2&\le C(1+A+L+v).
 \label{eq:pilot-weight}
\end{align}
The first bound follows by iterating the conditional moment generating
function for $b_j M_j(h_r)$. For the second, iteration and Markov give
$\sum_j M_j(h)^2\le4(L\log3+v)$ for either fixed contestant outside
an event of probability $e^{-v}$ each. The predictable part of each
$Z_j$ has absolute value at most $a_j$, so
$W_j^2\le 8a_j^2+4M_j(h)^2+4M_j(h_r)^2$.

The sum of the predictable means in the test score is at least
$(\kappa\Delta/2)\sum_j b_j W_j$. The centered test increments are
bounded by four since $W_j\le2\sqrt{m_j}$. The sum of conditional
variances is at most $\Delta\sum_j W_j^2$, because a row contributes
only on disagreement. The one-sided martingale Bernstein inequality
(Freedman's inequality) bounds the probability of a downward deviation
larger than $C(\sqrt{zv}+v)$ while the variance sum is at most $z$
by $e^{-v}$. Take $z=C\Delta(1+A+L+v)$ and use
\eqref{eq:pilot-weight}. With probability at least $1-4e^{-v}$ the
score for $h_r$ is at least
\[
 \frac{\kappa\Delta}{2}\left(\frac{\kappa A}{2}-\sqrt{2Av}\right)
       -C\left(\sqrt{\Delta(1+A+L+v)v}+v\right).
\]
This is positive if
$A\ge C_q[v/r+\sqrt{(L+1)v/r}]$, since $\Delta\ge r/32$.
Freedman's inequality is applied to the original sequence with
zero increments outside the test sets. No conditioning on future
pilot outcomes is involved.

Given $T$, take the most recent $M=4^L\le T$. Then
$S_M\ge(M/T)S_T\ge S_T/4$ by nonincreasing proportions.
Choose $u$ dyadic with $\epsilon/2<u\le\epsilon$. The theorem premise
ensures $M\ge S_M\ge C_q V/4$ with the constant chosen sufficiently
large, so $L\ge1$, $u$ is among the fitted scales and
\eqref{eq:pilot-distance} holds at $\tau=\eta_u$ except with probability
$\delta/2$. The number of comparisons involving the chosen representatives
at scales $r\ge u$ is at most $\exp(C_q d\log(e/u))$ by
\eqref{eq:pilot-pack}. Taking
$v=C'_q[d\log(e/u)+\log(1/\delta)]$ and using
\eqref{eq:pilot-energy} yields every required comparison with
conditional failure probability at most $\delta/2$. The scale selection
argument finishes the proof.
\end{proof}

\subsection{What knowing the schedule changes}

\begin{proposition}[Known proportions]
\statementlabel{prop:known-schedule-pilot}
For arbitrary deterministic known proportions, one policy satisfies
$\Pr\{R(f_T)>\epsilon\}\le\delta$ at each prescribed $T$ if
$S_T\ge C_q V$, with $V$ as in Theorem~\ref{thm:pilot-tournament}.
For a fixed disclosed schedule, almost-sure consistency on all
finite-VC realizable problems is possible exactly when $S_T\to\infty$.
Necessity already holds for a particular VC-one class.
\end{proposition}

\begin{proof}
Assign each row to whichever of a reserved set and a scoring set has
the smaller cumulative sum of $\rho_i^2$, breaking ties deterministically.
Their sums differ by at most one. At any computation time $M$, the
number of reserved features and the scoring energy $S'$ are both
at least $(S_M-1)/2$. Use the same candidate sets and scale selection,
with pair score
\[
 \sum_{i\text{ scoring}}\rho_i U_i\frac{h(X_i)-h'(X_i)}{2}.
\]
For $(h_r,h)$ in \eqref{eq:pilot-pair}, the predictable sum is at
least $\kappa\Delta S'/2$, the conditional variance sum is at most
$\Delta S'$ and the centered increments are bounded by two. The
martingale Bernstein inequality gives comparison failure at most
$\exp(-c_q\Delta S')$. The same distance event and union bound as
above prove the asserted bound whenever $S_M\ge C_q V$.

Compute a new classifier at the first crossing of each energy level
$2^s$, $s=1,2,\ldots$, retaining it until the next crossing. The
crossing dates are deterministic. The most recent crossing has
$S_M\ge S_T/2$ once $S_T\ge2$, so a constant adjustment gives the
claim for all prescribed dates. If $S_T\to\infty$, for any fixed
$\epsilon>0$ the bounds at the crossing dates with $\delta_s=2^{-s}$
are eventually summable. Borel--Cantelli and a countable sequence
of accuracies yield almost-sure consistency.

Conversely suppose $S_\infty<\infty$. Use an anchor and a second
input of mass $p$, with targets agreeing at the anchor and differing
at the second input. This class has VC dimension one. Extra shattered
points of zero mass may be added. At a common history and at the
second input, the two probabilities of disagreeing with the deployed
classifier are $z=(1-\rho_i)q$ and $z+\rho_i$ in some order.
The squared Hellinger distance, in the convention one minus affinity,
is at most
\[
 \tfrac12\rho_i^2\left(\frac1{z+\rho_i}+\frac1{1-z}\right)
    \le C_q\rho_i^2,
\]
by taking differences of square roots. Averaging over inputs gives
conditional affinity at least $1-C_q p\rho_i^2$. The clean seed
has affinity $1-p$. Integrating conditional affinities backwards
bounds the full affinity below by $1-p-C_q pS_\infty$, including
private learner coins in the experiment. Choose $p>0$ so small that
this is at least $7/8$. Total variation is then less than $1/2$,
so the two targets have average expected risk at least $p/4$ at
every date. Almost-sure consistency for both would contradict bounded
convergence.
\end{proof}

\section{A matching price for an unknown declining share}\label{sec:signal}
The usual fixed-noise lower bound costs a logarithm in the target error because a learner may
need to locate a rare label among many candidates \citep{gentile}. A second uncertainty is
the time at which the observations are informative. The next theorem quantifies both costs
together.

\begin{theorem}[Finite-horizon converse]\statementlabel{thm:converse}
In the model of Theorem~\ref{thm:pilot-tournament}, fix $0<\epsilon\le1/1024$,
$0<\delta\le1/10$, $d,T\ge1$ integers. There is a VC-$d$ class on which every policy admits
an input law, a target and a deterministic nonincreasing schedule, fixed before sampling, for
which
\[
   S_T\ge c_q\min\{T,V+\sqrt{JV}\},
       \qquad \Pr\{R(f_T)>\epsilon\}>\delta .
\]
For a learner given the whole schedule the analogous claim holds with $V$ in place of
$V+\sqrt{JV}$. The lower bounds allow arbitrary choices of the current classifier and a
separate terminal classifier.
\end{theorem}

\subsection{A more informative experiment}
Continue to use signs. Write $\beta=1-2q$, $L=(1+\beta)/(1-\beta)$, and use schedules for
which $\theta_i=L\rho_i\le1/2$. Given $X_i$ and the schedule, supply two independent signs
$W_i,C_i$ with respective means $\theta_i f^\star(X_i),\theta_i$, independently across rows.
This describes the conditional law. Only the features and signs are supplied, with the
schedule withheld in the hidden case. From these signs simulate a displayed sign with mean,
conditional on the signs and the current classifier,
\[
              \beta g_i(X_i)+(W_i-\beta g_i(X_i) C_i)/L.
\]
Its absolute value is at most $\beta+(1+\beta)/L=1$ and its conditional mean after averaging
the signs is $\rho_i f^\star(X_i)+(1-\rho_i)\beta g_i(X_i)$. This simulates every adaptive
policy by the same kernel. It even gives the learner a noisy separate measurement of the
genuine share. The seed is supplied separately.

\begin{lemma}[Hidden smooth schedules]\statementlabel{lem:mixture}
Let $\xi_k$ be independent Bernoulli variables with means $p_k\le1/2$, $k\ge1$. Set
\[
 a_k(i)=\frac{2^k}{i+4^k},\qquad
 \theta_i=c_0\sum_{k\ge1}\xi_k a_k(i),\qquad \rho_i=\theta_i/L
\]
for a sufficiently small absolute $c_0>0$. Let $\mathbb P_f$ be the mixture law of the
enriched experiment without the seed through any finite $T$, at target $f$. Then
\begin{align}
 D_{\mathrm{KL}}(\mathbb P_f\Vert\mathbb P_{f'})
    &\le C P(f\ne f')\sum_k p_k^2, \label{eq:mixkl}\\
 S_T&\ge c_q\sum_{k:4^k\le T}\xi_k. \label{eq:mixenergy}
\end{align}
Whenever at least one component is active, the schedule is strictly decreasing, tends to
zero, and $\rho_{i+1}/\rho_i\ge i/(i+1)$.
\end{lemma}

\begin{proof}
Splitting the sum at $4^k=i$ gives $\sum_k a_k(i)\le4/\sqrt i$, so $c_0=1/16$ suffices. Each
kernel has the stated monotonicity and ratio. For $k\le l$, splitting the rows at $4^k,4^l$
and using the bounds $a_k(i)\le\min(2^{-k},2^k/i)$ gives
\[
 \sum_{i\ge1} a_k(i)a_l(i)\le C(1+l-k)2^{k-l}.
\]
The ranges contribute $2^{k-l}$, at most $C(l-k)2^{k-l}$, and at most $C2^{k-l}$,
respectively. Also $\sum_{i\le4^k}a_k(i)^2\ge1/4$. Positivity gives \eqref{eq:mixenergy}. The
upper Gram bound and $2p_kp_l\le p_k^2+p_l^2$ imply
\begin{equation}\label{eq:gram}
 \sum_i\Big(\sum_k p_k a_k(i)\Big)^2\le C\sum_k p_k^2.
\end{equation}

Here is the step that charges uncertainty in the schedule only on inputs where the two
targets differ. First take finitely many components and condition on the input sequence.
Recode $W_i$ by multiplying it by $f(X_i)$. Under $f$ all sign coordinates now have mean
$\theta_i$ conditional on the activations. Call their mixture mass function $Q(z)$. Under
$f'$ the density is $Q(z^D)$, where $D$ flips the first sign on rows with $f(X_i)\ne
f'(X_i)$. Telescope $\log Q(z)-\log Q(z^D)$ by flipping these coordinates in any fixed order.

At the step for row $i$, let $y$ be the other coordinates after the preceding flips and let
$\bar\theta_i(y)$ be the posterior mean of $\theta_i$ calculated using $Q$ and $y$, omitting
the coordinate being flipped. The log difference for this step is exactly
\[
                  2z_{i,1}\operatorname{arctanh}(\bar\theta_i(y)).
\]
We control the posterior under the actual law of the partially flipped data. Given all
activations except $k$, the posterior odds of $\xi_k=1$ based on $y$ are at most
\[
 \frac{p_k}{1-p_k}
 \exp\left(c_0\sum_{(l,j)\ne(i,1)}a_k(l)y_{l,j}\right).
\]
Indeed each factor in the likelihood is proportional to $1+u y_{l,j}$ with $u\ge0$, and the
derivative of $\log(1+u y_{l,j})$ is at most $y_{l,j}$ for either sign. The upper bound is
independent of the other activations, so it also bounds the posterior probability after
averaging over them.

Condition on the true activation vector. All transformed coordinates in $y$ are independent,
with means of absolute value at most $4c_0/\sqrt l$. The expectation of the exponential is
bounded by an absolute constant by Hoeffding's lemma, since $\sum_l a_k(l)^2\le C$ and
$\sum_l a_k(l)/\sqrt l\le C$ by splitting at $4^k$. Therefore
\[
  \mathbb E[\bar\theta_i(y)\mid \xi,X_{1:T}]\le C\sum_k p_k a_k(i).
\]
The unflipped current sign is conditionally independent of $y$ and has mean $\theta_i$. Using
$\operatorname{arctanh}(u)\le2u$ for $u\le1/2$ and averaging over $\xi$ bounds the expected
log difference by $C(\sum_k p_k a_k(i))^2$. Sum over the changed rows, average over the
common feature law, and use \eqref{eq:gram}. For infinitely many components pass to the limit
in the finite sign experiment at each fixed input sequence. Uniform convergence of the means
at each row and a positive lower bound on sign probabilities for fixed $T$ justify the
passage.
\end{proof}

\subsection{Testing rare locations and obtaining the confidence term}
\begin{proof}(Theorem~\ref{thm:converse})\enspace
We describe the argument with a number $B$ such that for every pair of targets the enriched
nonseed KL is at most $B P(f\ne f')$. A fixed small constant share gives $B\le C_q S_T$ by
the Bernoulli KL bound in the enriched experiment. Lemma~\ref{lem:mixture} gives $B=C\sum
p_k^2$ for a mixture whose schedule is hidden.

For the dimension term let $K=\lfloor1/(8\epsilon)\rfloor\ge128$. Use the uniform
distribution on $d$ groups of $K$ points and one independent uniform positive position in
each group, giving VC dimension $d$. Reveal the locations outside a given group. The seed
contains at most $h(1/K)/d$ nats about that position, with $h$ binary entropy. Conditional on
the seed the schedule prior is unchanged. The common reference with no positive in this group
need not belong to the class. It bounds the additional mutual information by $B/(dK)$, since
the conditional priors may be arbitrary and the enriched data are independent of the seed
given the target. Thus if $B\le c d\log(e/\epsilon)/\epsilon$, Fano's inequality gives error
at least $1/2$ in each group. Decode a classifier to its closest singleton in each group. An
incorrect decision costs at least $1/(dK)$ in risk. With probability at least $1/3$ at least
a quarter of the decisions are wrong, giving risk greater than $\epsilon$.

For confidence take a variable bit of mass $2\epsilon$ and an anchor, padding the class with
$d-1$ zero-mass coordinates. On missing that bit in the seed, the two experiments have KL at
most $2\epsilon B$. For equal priors the Bretagnolle--Huber inequality gives average failure
at least
\[
                 (1-2\epsilon)\exp(-2\epsilon B)/4 .
\]
When $\log(1/\delta)>d\log(e/\epsilon)$ and $B\le c\log(1/\delta)/\epsilon$, this is greater
than $3\delta$ for a sufficiently small constant $c$. Choosing whichever term is larger,
$B\le c V$ suffices for failure greater than $2\delta$.

A constant share $\rho_i=c_q'\sqrt{\min(1,V/T)}$ with sufficiently small $c_q'$ establishes
the known-schedule lower bound. It also suffices when $J\le A V$ for any fixed large $A$,
adjusting constants. Otherwise put $m=\lfloor\log_4 T\rfloor$ and take $p_k=\alpha\sqrt{V/m}$
for $1\le k\le m$, zero elsewhere. First choose $\alpha>0$ small so that $C\alpha^2 V\le cV$,
then $A$ large so $p_k\le1/2$ and $\exp(-\alpha\sqrt{mV}/8)\le\delta/2$. These choices work
because $m\asymp J$ in this regime and $V\ge\log(1/\delta)$. Except with probability
$\delta/2$, at least $\alpha\sqrt{mV}/2$ components are active. By \eqref{eq:mixenergy} these
schedules have $S_T\ge c_q\sqrt{JV}$. Removing the exceptional schedules leaves average
failure greater than $\delta$. Some deterministic schedule and fixed target therefore witness
the claim. The schedule is sampled once before all observations in this proof.
\end{proof}

\section{A clean seed and a batch of any size}\label{sec:batch}

We finish the proof of Theorem~\ref{thm:hidden} and give its disclosed-schedule counterpart
measured in squared mass. Return to the original protocol. The seed has $n$ genuine examples,
generation $t$ has $n$ observations, and all synthetic labels use the same classifier
$f_{t-1}$. Write $T=nt$ for the number of mixed rows. Use row indices for $\rho_i$ and $S_T$
as before. A single genuine probability $\lambda_j$ for generation $j$ gives $S_T=n\sum_{j\le
t}\lambda_j^2$. Sources and flips are independent with deterministic probabilities as in
Appendix~\ref{sec:pilot-tournament}. Here $q$ is fixed, known and strictly positive.

\begin{theorem}[Two ways to achieve a target accuracy]\statementlabel{thm:batch}
Let $0<\epsilon\le1/1024$, $0<\delta\le1/10$, and use $U,V,J$ from Section~\ref{sec:hidden}. Put
\[
 D_T=
 \begin{cases}
 V&\text{for a disclosed schedule},\\
 V+\sqrt{JV}&\text{for an unknown nonincreasing schedule}.
 \end{cases}
\]
In either experiment there is one policy for each $\delta$, independent of the deadline and
accuracy, such that at every prescribed generation $t\ge1$,
\[
 n\ge C U\quad\text{or}\quad S_T\ge C_qD_T
 \quad\Longrightarrow\quad \Pr\{R(f_t)>\epsilon\}\le\delta .
\]
Conversely, whenever $n\le c U$, every policy fails with probability greater than $\delta$ on
some realizable problem of VC dimension $d$ and some schedule with
\[
                    S_T\ge c_q\min\{T,D_T\}.
\]
The hard schedules may be taken constant within each generation. Even the lower bound for a
disclosed schedule uses only a constant share.
\end{theorem}

\begin{proof}
\emph{Combining two estimators without knowing the share.}
The mixed estimators in Appendix~\ref{sec:pilot-tournament} require only that the classifier
producing the labels be predictable. They can run internally even if another rule chooses the
classifier. Their output at any deterministic row $M$ uses data only through $M$. All
intermediate computations can be deferred to a generation boundary.

Train a clean classifier $h_0$ on three disjoint seed blocks as in Appendix~\ref{sec:clock}.
Set $A=K_0(d+\log(6/\delta))/n$ for a sufficiently large constant $K_0$. With probability at
least $1-\delta/3$, $R(h_0)\le A$. At generation $t$, take the mixed candidate $h$ computed
through $T-n$ with arbitrary initialization. Let $\widehat D$ be the fraction of the last $n$
inputs on which $h$ and $h_0$ disagree. Release $h$ if $\widehat D\le4A$, otherwise release
$h_0$. This test needs no estimate of the share.

The last $n$ features are fresh conditional on both classifiers and the preceding history.
Writing $D=P(h\ne h_0)$, binomial tails give, except with probability at most $\delta/3$,
\[
        D\le2A\ \Longrightarrow\ \widehat D\le4A,
        \qquad
        \widehat D\le4A\ \Longrightarrow\ D\le8A .
\]
On the clean and test events, the released risk is at most $9A$. This proves the first
sufficient condition and covers all cases with $\epsilon\ge9A$.

Otherwise $n<C' U$. When $S_T\ge C_qD_T$, sufficiently large constants give $T>n$ and
$S_{T-n}\ge S_T-n\ge S_T/2$. The mixed bound with accuracy $\epsilon/9$ and confidence
parameter $\delta/3$ applies at $T-n$, since these changes increase $D_T$ by at most a
constant factor. With the remaining failure probability $\delta/3$ excluded,
$R(h)\le\epsilon/9<A$, so $D\le2A$ and the test accepts. All three events are for this
prescribed release. No conditioning on the success of past tests is used.

\paragraph{How many locations can the seed eliminate?}
Use the enriched experiment and write $B$ for the coefficient of $P(f\ne f')$ in its
mixed-data KL bound as in Appendix~\ref{sec:signal}. Put $\ell=\log(1/\delta)$. We prove that
$B\le c' V$ still forces average failure above $2\delta$, for sufficiently small $c,c'$. The
seed contains genuine labels and must be charged separately.

If $\ell>d\log(e/\epsilon)$, use the two targets differing on a point of mass $2\epsilon$.
Missing this point in the seed gives the lower bound
\[
             (1-2\epsilon)^n\exp(-2\epsilon B)/4>2\delta ,
\]
since $n\epsilon\le 2c\ell$ and $\epsilon B\le 2c'\ell$.

Otherwise use the $d$ groups of $K=\lfloor1/(8\epsilon)\rfloor$ positions from
Appendix~\ref{sec:signal}, and reveal the other groups' positive positions when decoding
group $j$. The additional information from the mixed experiment is bounded by $B/(dK)$ even
after observing the seed. The law of the hidden schedule is unchanged by the seed given the
target. If $\ell\le d$, the seed contributes at most $n h(1/K)/d\le Cc\log K$ nats by
conditional independence of the seed rows given the target and subadditivity of entropy. This
and $B/(dK)\le Cc'\log K$ give failure at least $1/3$ by the same Fano and decoding argument.

For $d<\ell\le d\log(e/\epsilon)$, let $A_0$ be the event that no seed label is positive. Its
probability does not depend on the target and satisfies
\[
          \Pr(A_0)=(1-1/K)^n\ge \exp(-2n/K)\ge\delta^{1/8}.
\]
Here $n\epsilon\le2c\ell$. Conditional on $A_0$ the prior over positions is still uniform.
Given the target the seed rows are now independent, each choosing a uniform group and then a
uniform negative position in that group. For a common reference law replace the draw inside
group $j$ by a uniform position among all $K$ choices, always reporting a negative label. The
conditional seed information about the positive position in group $j$ is thus at most
\[
       \frac{n}{d}\log\frac K{K-1}\le\frac{2n}{dK}\le Cc\log K .
\]
The mixed bound is unchanged. Conditional failure is at least $1/3$, and
$\delta^{1/8}/3>2\delta$. This conditioning is useful when the accuracy logarithm dominates
the confidence term but the seed is large enough to find many positives on typical draws.

\paragraph{Keeping one probability throughout a generation.}
The constant-share part of Theorem~\ref{thm:converse} applies verbatim. For the hidden case
with $J>A_1 V$ for a sufficiently large constant $A_1$, use the mixture of
Lemma~\ref{lem:mixture}, keeping only indices $n\le4^k\le T$ and replacing each kernel by
\[
                    \bar a_k(i)=\frac{2^k}{n\lceil i/n\rceil+4^k}.
\]
There are $m\asymp J$ such indices, since $n\le c U\le V$. The kernels decrease pointwise
relative to the original ones, so every upper estimate on the posterior and the Gram sums
still applies. On $i\le4^k$, the denominator is at most $3\cdot4^k$, hence
$\sum_{i\le4^k}\bar a_k(i)^2\ge1/9$. Use $p_k=\alpha\sqrt{V/m}$ on these indices. Choosing
$\alpha$ small and then $A_1$ large gives $B\le c' V$ and probability at most $\delta/2$ that
$S_T<c_q\sqrt{JV}$ by the same Chernoff bound. Discarding those schedules and averaging fixes
the instance. All simulating kernels allowed arbitrary rowwise actions, which include one
fixed classifier per generation.
\end{proof}

\section{Which infinite streams admit a common consistent learner?}\label{sec:infinite}
This and the following appendix give the long-run results mentioned at the end of
Section~\ref{sec:hidden}. A finite-horizon obstruction alone cannot rule out consistency for
each individual trajectory of proportions. The following criterion keeps a single schedule
for the entire stream. We continue with one seed, one row per generation and a fixed known
$q>0$.

\begin{theorem}[A growth criterion for hidden proportions]\statementlabel{thm:infinite}
Fix any finite-valued nonnegative nondecreasing function $F$ on the positive integers.
Consider the family of deterministic nonincreasing schedules in $[0,1]$ satisfying
\[
                 S_{4^m}\ge F(m)\quad\text{for all sufficiently large }m .
\]
If
\begin{equation}\label{eq:criterion}
              \sum_{s\ge1}\frac{F(2^s)^2}{2^s}=\infty,
\end{equation}
one policy knowing $F,q,\mathcal H$ has almost-sure risk convergence to zero for every
schedule in the family and every realizable distribution of finite VC dimension. Conversely,
if the series converges, no single learner is even consistent in expected risk over this
family, already for a two-point problem. The failing schedule can be chosen with
$S_T\to\infty$, $0<\rho_{i+1}<\rho_i\le1/\sqrt i$, and $\rho_{i+1}/\rho_i\ge i/(i+1)$.
\end{theorem}

\begin{proof}
\emph{Pooling many deadlines.}
Put $m_s=2^s$, $F_s=\min\{F(m_s),m_s\}$ and
$D_H=\sum_{s=1}^H F_s^2/m_s$. Clipping preserves divergence, as either finitely many terms
change or infinitely many clipped terms already exceed one. At deadline $T_H=4^{m_H}$ use the
$m_H$ blocks of the pilot comparison in Appendix~\ref{sec:pilot-tournament}. Give block $j$
the deterministic additional weight
\[
   w_j=\sum_{s\le H:j\le m_s}F_s/m_s,\qquad 1\le j\le m_H .
\]
These weights are nonincreasing in $j$. Their squared norm is at most $C D_H$, since expansion gives
\[
 \sum_j w_j^2=\sum_{s,l\le H}
   \frac{F_s}{\sqrt{m_s}}\frac{F_l}{\sqrt{m_l}}2^{-|s-l|/2}
 \le C D_H
\]
by $2xy\le x^2+y^2$. Write $W=\max_j w_j\le C\sqrt{D_H}$. With the notation $a_j,b_j$ of
\eqref{eq:pilot-energy}, put $A=\sum_j w_j b_j^2$. Summing \eqref{eq:pilot-energy} over
prefixes shows
\[
 A\ge \frac1{12}\sum_{s\le H}\frac{F_s}{m_s}(S_{4^{m_s}}-4)
    \ge (D_H-O(1)-4W)/12\ge cD_H
\]
eventually. The finite omitted prefix depends only on the schedule and $F$. Also $\sum_j
w_j^2 a_j^2\le W^2+4WA$ by monotonicity of $w_j$.

Keep the representative sets and selection rule of Appendix~\ref{sec:pilot-tournament}. Use
score $\sum_j w_j W_j V_j$ for each pair. We give the concentration details because the
weights re-use evidence from many prefixes. For a fixed desired accuracy, consider a required
comparison at any of its finitely many coarser scales. Fix the reserved features on the good
distance event. Let $\Delta$ be the competitors' true distance, bounded below by a positive
constant depending on accuracy. From the pilot lower drift and the conditional sub-Gaussian
estimate,
\[
 \Pr\left\{\sum_j w_j b_j W_j<\kappa A/4\right\}
     \le \exp(-c_q A/W).
\]
Indeed the variance proxy is at most $\sum w_j^2 b_j^2\le WA$. The test score therefore has
predictable sum at least $\kappa^2\Delta A/8$ off this event. The centered test score is a
martingale sum with mean square at most
\[
 \Delta\sum_j w_j^2\,\mathbb E W_j^2
   \le C\Delta\sum_j w_j^2(1+a_j^2)
   \le C\Delta(D_H+W A),
\]
where expectations are conditional on the reserved features. Chebyshev's inequality gives
comparison failure $O_{q,\epsilon}(D_H^{-1/2})$. This argument uses the lower bound on the
predictable sum as a separate event. Conditioning test increments on that event would
generally invalidate the calculation.

Update at the first $H$ crossing each level $D_H\ge 2^l$, $l\ge1$, with one update for
repeated crossings at a common date. Keep the last release in between. For each fixed
accuracy, the number of required comparisons is bounded independently of $H$ by
\eqref{eq:pilot-pack}. The distance-event failure is summable at the distinct update dates by
\eqref{eq:pilot-distance}, for example with $\zeta=H^{-2}$ for large $H$. So are the
comparison errors. Borel--Cantelli, then a countable collection of accuracies, proves
almost-sure convergence. The rule never needs the date at which the growth condition begins
to hold.

\paragraph{A fixed-schedule obstruction.}
If the series converges, choose independent activations in Lemma~\ref{lem:mixture}. For
$2^{s-1}\le k<2^s$ and $s\ge s_0$ take
\[
             p_k=B_q\,[F(2^{s+1})+s^2]/2^s
\]
and set earlier probabilities to zero. Choose $B_q$ large enough below, then $s_0$ large. The
sum $\sum_k p_k^2$ can be made arbitrarily small since it is bounded by a constant times the
tail of \eqref{eq:criterion} plus $\sum_{s\ge s_0}s^4/2^s$. All $p_k\le1/2$ for large enough
$s_0$. A Chernoff bound and Borel--Cantelli give at least $B_q[F(2^{s+1})+s^2]/4$ active
components in each sufficiently late block almost surely. If $2^s\le m<2^{s+1}$, all those
components contribute to $S_{4^m}$. Equation~\eqref{eq:mixenergy} yields $S_{4^m}\ge F(m)$
and divergence for sufficiently large $B_q$. The smoothness properties follow from the same
lemma.

Take two equiprobable inputs and two targets agreeing on one and differing on the other.
Conditional on the seed showing the common label at the common input, the prior over
schedules is unchanged. The KL bound \eqref{eq:mixkl} can be made less than $1/8$ uniformly
in $T$. Pinsker's inequality gives a positive constant lower bound on the average error in
predicting the other bit at every horizon. If expected risk converged to zero on every fixed
schedule in this probability-one family and for both targets, bounded convergence would force
the same for the mixture, a contradiction. In fact some fixed pair has positive limsup
expected risk.
\end{proof}

\paragraph{Two streams with the same order of squared mass.}
For $F(m)=\sqrt m/\log^a(e m)$ at large $m$, the series behaves as $\sum_s s^{-2a}$. When
$a>1/2$, the preceding random construction even has $S_{4^m}\asymp_q F(m)$ almost surely for
all large $m$, with constants also allowed to depend on $a$. To see the upper bound, Chernoff
and Borel--Cantelli bound the number of activations in each late block by twice its mean. The
block means grow geometrically eventually, so $\sum_{k\le m}\xi_k=O_q(F(m))$. Use the Gram
estimate for $k\le m$ and $\sum_{k>m}a_k(i)\le2^{-m}$ on the first $4^m$ rows. This proves
the asserted upper bound and permits the same restriction when extracting a deterministic
hard schedule.

For comparison take the regular schedule, up to a fixed positive constant,
\[
       \rho_i=i^{-1/2}\log(ei)^{-1/4}
                 [\log\log(e^e i)]^{-a/2}.
\]
Summing its square by the substitution $u=\log(ei)$ gives order $\sqrt{\log T}/(\log\log
T)^a$ at large $T$. The change of variables reduces the integral to order $\int^x
u^{-1/2}(\log u)^{-a}du\asymp\sqrt{x}/(\log x)^a$, as follows by differentiation. If only the
shape is supplied, a fixed unknown positive multiplier still allows consistency. Use the
known-shape weights in Proposition~\ref{prop:known-schedule-pilot}. The predictable drift is
multiplied by the true multiplier, the variance bound is unchanged, and the squared shape sum
diverges. The lower bound quantifies the difficulty of a single learner working across
unknown shapes.

\section{How often must the generator's actual draw be recorded?}\label{sec:records}

A service may store a generator's potential label even on rows that ultimately receive a
genuine label. A random seed that reproduces that same draw suffices. An independent new draw
generally does not. The source bit stays hidden. For related provenance information in
discrete distribution estimation see \citet{masked}.

\subsection{Which observations are worth recording at a fixed deadline?}
First consider the disclosed probabilities of Theorem~\ref{thm:main}. Use binary labels and
record $g(X_i)\oplus F_i$ on a prespecified subset. On recorded rows we then know $F_i$. Keep
$\widetilde Y_i$ when $F_i=0$ and substitute $g(X_i)$ otherwise. These rows now behave as
exact copies with genuine probability $(1-q_i)\rho_i\ge\rho_i/2$.

For the converse reveal the source on recorded rows. In the three cases of
Section~\ref{sec:lower}, use \eqref{eq:entropy}, include recorded rows among the saturated
rows, and bound one minus affinity at the variable input by $\rho_i$, respectively. Thus up
to constants each recorded row is worth $\rho_i$. Given the probabilities in advance and a
fixed number of records, maximizing this clean sample bound at accuracy $\eps$ amounts to
choosing the largest differences $\rho_i-w_i(\eps)$.

\subsection{How many records suffice when the shares are unknown?}
Use signs and write $\sigma_i=(-1)^{F_i}$. The potential label now reads $g_i(X_i)\sigma_i$,
where $g_i$ is the classifier in use on row $i$. Retaining one draw costs one unit. Here
$B(T)$ denotes a count of records, separate from the effective sample size $B_t(x)$ in
\eqref{eq:value}. A deterministic nondecreasing integer cap $B(T)\le T$ bounds the cumulative
number of records through every date $T$ on every sample path. A decision may use the past,
the present input and even the displayed label, but must be made before seeing the hidden
draw or the source. There is one seed and one row per generation, a fixed known $0<q\le1/2$,
independent source bits with deterministic unknown nonincreasing means, and a realizable
target.

\begin{theorem}[A sharp cumulative budget]\statementlabel{thm:budget}
For $1\le u\le2$, suppose the only promise on the schedule beyond monotonicity is
$\sum_i\rho_i^u=\infty$. A common learner with $R(f_t)\to0$ almost surely on every such
stream and every finite-VC realizable problem exists if and only if
\[
                     \liminf_{T\to\infty}\frac{B(T)}{T^{1/u}}>0 .
\]
If this condition fails, some deterministic nonincreasing schedule with $\rho_i\to0$ defeats
even consistency in expectation on a VC-one problem. The positive rule can choose its
recording dates in advance using only the cap. The converse allows adaptive recording.
\end{theorem}

\begin{table}[ht]
\caption{Minimum cumulative budget for consistency over all unknown nonincreasing schedules under the stated promise (Theorem~\ref{thm:budget}). Each record stores the actual potential draw.}\label{tab:budget}
\centering\small
\begin{tabular*}{\linewidth}{@{\extracolsep{\fill}}lccc@{}}
\toprule
Divergent sum & $\sum_i\rho_i^2$ & $\sum_i\rho_i^{3/2}$ & $\sum_i\rho_i$\\
\midrule
Budget order & $\sqrt{T}$ & $T^{2/3}$ & $T$\\
\bottomrule
\end{tabular*}
\end{table}

\begin{proof}
\emph{Sufficiency.}
At each row record the draw whenever the cap allows. The resulting deterministic count
satisfies $L_T=\min\{L_{T-1}+1,B(T)\}$, $L_0=0$. Either every row since $\lfloor T/2\rfloor$
was recorded or the cap was reached at some such date. Thus $L_T\ge cT^{1/u}$ eventually
under the stated condition. Write $l_i=L_i-L_{i-1}$.
For a fixed $T$ set $d_i=\rho_i-\rho_{i+1}$ for $i<T$ and $d_T=\rho_T$. These coefficients
are nonnegative. Express the vector of shares as a sum of prefix indicators and apply the
$\ell_u$ triangle inequality to obtain
\[
 \left(\sum_{i\le T}\rho_i^u\right)^{1/u}
 \le\sum_{i\le T}d_i i^{1/u}
 \le C_0+C_1\sum_{i\le T}d_i L_i
 = C_0+C_1\sum_{i\le T} l_i\rho_i .
\]
Here the finite initial part is bounded since $\sum d_i\le1$. Therefore the genuine mass at recording dates diverges.

Use just recorded rows where $\sigma_i=1$, detectable by comparing the potential prediction
to $g_i(X_i)$. They form an exact-copy stream with independent exogenous selection. The
expected number of genuine rows in it is $(1-q)\sum_{i\le T}l_i\rho_i$. Run
Theorem~\ref{thm:adaptive} on this subsequence, keeping the last classifier at other dates.
By independence the count diverges almost surely. Conditioning on the source and flip coins
and then averaging as in Appendix~\ref{sec:clock} gives also
\[
        \mathbb E\sup_{t\ge T}R(f_t)
           \le\frac{Cd}{1+(1-q)\sum_{i\le T}l_i\rho_i}.
\]
The same rule works for every $u$ in the theorem.

\paragraph{Necessity.}
Suppose the lower limit is zero. Choose integers $N_{k+1}\ge4N_k$ so large that
$B(N_k)N_k^{-1/u}\le 2^{-k}$. Set $a_k(i)=N_k^{-1/u}\mathbf1\{i\le N_k\}$, let $\xi_k$ be
independent with $\Pr(\xi_k=1)=b/k$ for a small $b>0$, and define
\[
              \rho_i=\frac{c}{L}\sum_{k\ge1}\xi_k a_k(i),
 \qquad L=(1+\beta)/(1-\beta),\quad \beta=1-2q.
\]
Choose $c$ small. These schedules are nonincreasing and tend to zero. For every active $k$,
rows in $(N_{k-1},N_k]$ contribute at least $(3/4)(c/L)^u$ to the promised sum, where
$N_0=0$. There are infinitely many activations almost surely by independence.

The proof of Lemma~\ref{lem:mixture} applies to these kernels with the same universal
constants up to numerical changes. Explicitly, $a_k(i)\le N_k^{-1/2}\mathbf1\{i\le N_k\}$, so
$\sum_k a_k(i)\le2/\sqrt i$,
$\sum_i a_k(i)/\sqrt i\le2$ and $\sum_i a_k(i)a_l(i)\le2^{-|k-l|}$. These are all the upper
estimates used in the posterior and Gram arguments. Thus with no logging the mixture
distributions for the two targets from Theorem~\ref{thm:infinite}, conditional on the common
seed, have total variation at most $C b$ uniformly in time.

To handle adaptive decisions, compare the real protocol to a simulation that answers every
request by returning the displayed label as the supposed synthetic prediction. The latter is
a common postprocessing of the no-log data, with recursive actions simulated in order. Couple
the two processes until the first recorded genuine row. Before seeing the hidden draw,
conditional on a fixed schedule, target, past, input and displayed label, the probability
that this row is genuine is at most
\[
                \frac{\rho_i}{(1-\rho_i)q}\le2\rho_i/q.
\]
This also holds if the recording decision uses fresh private randomness. It follows by Bayes'
rule since either sign has synthetic probability at least $q$. In the simulated run, for the
possibly random recording indicators $l_i$ the pathwise budget gives
\[
       \sum_i l_i\rho_i
       \le (c/L)\sum_k \xi_k N_k^{-1/u}B(N_k)
       \le c/L.
\]
A union bound therefore bounds the change in each target's law by $2c/(qL)$ in total
variation, uniformly even after conditioning on the common seed. Choose $b,c$ small so the
total variation between the two actual experiments stays below $1/2$. The same two-target
test and bounded convergence argument as before give a fixed hard schedule. This covers
policies that choose classifiers using previously recorded draws as well as policies that
adapt the recording dates.
\end{proof}

\paragraph{When the schedule has additional structure.}
This is a guarantee over a whole class. If, for example, $\rho_i$ is a fixed unknown multiple
of $i^{-1/2}$, weighted scores already suffice with no records. A vanishing recording density
is useful precisely because the family with $\sum\rho_i^2=\infty$ permits much less regular
behavior than a single prescribed functional form.

\begin{corollary}[Long streams with batches]\statementlabel{cor:batch-infinite}
For each fixed $n$, the criteria of Theorems~\ref{thm:infinite} and \ref{thm:budget} are
unchanged, counting time and records in rows. They hold even if the family of schedules is
restricted to shares that are constant within each generation.
\end{corollary}

\begin{proof}
Without records, run the procedure of Appendix~\ref{sec:infinite} internally and release its
latest estimate at each batch boundary. Its estimates allow any predictable classifiers and
converge almost surely, hence also along batch boundaries. For the converse use the rounded
kernels $\bar a_k$ of Appendix~\ref{sec:batch} for all sufficiently large $k$. The lower
energy constant becomes $1/9$ in place of $1/4$ before scaling. There are still infinitely
many activations and the posterior estimate is unchanged. The common seed has probability
$2^{-n}>0$, enough for the bounded convergence argument. Rounded shares decrease strictly
across generations with consecutive ratio at least $j/(j+1)$.

Use the greedy recording dates of Appendix~\ref{sec:records}. Give the rule of
Theorem~\ref{thm:adaptive} the label $g_i(X_i)$ unless the row was recorded with
$\sigma_i=1$, in which case give it the displayed label. This simulates exact copying with
independent genuine probabilities $l_i(1-q)\rho_i$ and a fixed classifier within each batch.
Thus
\[
 \mathbb E\sup_{s\ge t}R(f_s)
 \le \frac{Cd}{n+(1-q)\sum_{i\le nt}l_i\rho_i}.
\]
The rule does not use $q$. For independent unannounced $q_i\le1/2$, replace $1-q$ by $1/2$.
Recording just the source bit and supplying copies except on recorded genuine rows gives
factor one.

For necessity choose the sparse $N_k$ to be multiples of $n$. Rounding down large dates loses
at most a factor two in $B(N_k)N_k^{-1/u}$ by monotonicity of the cap. The prefix kernels are
then constant within batches. Again the common seed costs a fixed factor $2^{-n}$. Even if
each record includes the source bit, the simulation can declare every request synthetic and
return the displayed label. Answers agree until the first recorded genuine row, with the same
probability bound.
\end{proof}

\section{Three examples of the cost of losing source tags}\label{app:noise}

\subsection{How many examples can a lifetime of data be worth?}

For $\rho_j=1/j$ and $q_j=1/1000$, each row in generation $j$ has
$I_i=\frac{1000}{999}(1/j-1/(j+999))$. Since $w_i(\eps)\le2I_i$, telescoping gives
\[
 n\le B_t(\eps)\le n+2\sum_{i\le nt}I_i
 \le n\left(1+\frac{2000}{999}\sum_{j=1}^{999}\frac1j\right)<17n
\]
by $\sum_{j=1}^{999}1/j\le1+\log 999$. Thus even knowing all shares and the deadline cannot
improve the minimax order over the seed alone. For fixed $q>0$ the summand $1/[j(1+q(j-1))]$
changes from order $1/j$ to order $1/(qj^2)$ around $j=1/q$.

\subsection{The cost of using one classifier for all synthetic labels}\label{app:frozen}

Suppose we fix $g$ after one seed example but allow a separate final classifier. Take
$\rho=1/2$, $q=0$, confidence $90\%$ and $K=\lfloor1/(4\eps)\rfloor\ge256$. We exhibit a
VC-$3$ class where fixing $g$ costs $\Theta(K\log K)$ observations, versus $\Theta(K)$ with
updates, even for a known input law.

The difficulty is that silence at an input can have two explanations. The classifier may be
correct there, or no genuine label has yet arrived there.

All targets label the anchor $0$ by zero. On positive integers they have the form
$f_{b,j}(x)=b\oplus\ind\{x=j\}$ for a bit $b$ and $j\ge1$. They shatter any positive triple
but allow no two-against-two split on four points off the anchor. Put half the mass at $0$
and spread the rest uniformly over $[K]=\{1,\ldots,K\}$. Success requires every label on
$[K]$ to be correct.

\paragraph{One fixed classifier.}
Choose an independent fair bit $B$ and uniform $J\in[K]$. Condition on the seed falling at
the anchor and fix the learner's coins. This fixes $g$ independently of $(B,J)$. The event
$E=\{g(J)\ne B\}$ has probability $1/2$. Given $E$, each $j$ has exactly one compatible bit
$B$, so $J$ stays uniform. Reveal $B$ to the decoder.

For each $B$, compare with a reference using the same $g$ and labeling every positive integer
by $B$. Only the label law at $J$ differs. There the actual label equals $g(J)$ with
certainty, while the reference label is fair. Hence each row contributes divergence $(\log
2)/(2K)$. For $m$ rows $Z$, keeping the anchor and coins implicit,
\[
 I(J;B,Z\mid E)\le\log 2+I(J;Z\mid B,E)\le\log 2+\frac{m\log 2}{2K}.
\]
The second bound uses average divergence to the reference for the revealed $B$. Success
identifies $J$ as the unique exception to $B$. Fano's inequality gives
\[
 \Pr\{R(\widehat f)>\eps\mid E\}
 \ge 1-\frac{2\log 2+m(\log 2)/(2K)}{\log K}
 \ge \frac12\qquad\text{for }m\le \tfrac12 K\log K.
\]
The anchor and $E$ each have probability $1/2$ in turn. Averaging over the learner's coins
gives failure at least $1/8$ for some target.

Conversely, freeze $g\equiv0$ and predict one exactly where a one was observed. Each truly
positive point produces a one with probability $1/(4K)$ per row, so a union bound gives
failure at most $K e^{-m/(4K)}$.

\paragraph{Allowing updates.}
Theorem~\ref{thm:main} gives $O(K)$ rows. Targets $f_{0,1}$ and $f_{0,2}$ have identical
transcripts whenever neither location appears. Average failure is at least
$\tfrac12(1-1/K)^{m+1}$, giving $\Omega(K)$.

If only the final risk matters, even a fresh fair constant prediction per row suffices.
Disagreements then certify genuine labels and occur with probability $1/4$ independently of
the input. The retained examples are clean i.i.d.\ draws, so the usual PAC bound gives $O(K)$
observations. The intermediate releases, however, can have high risk.

\clearpage
\subsection{A check against random classification noise}

When $q=1/2$, the synthetic label is a fair bit independent of the current classifier. For
constant $\rho$ the mixed examples are ordinary examples with independent symmetric
classification noise $\eta=(1-\rho)/2$. For fixed $0<\eta<1/2$ and fixed confidence,
\eqref{eq:constant} gives a worst-case cost proportional to $d\log(e/\eps)/\eps$. The
logarithm is necessary even for a single fixed class of dimension one, as in the location
argument of \citet[Theorem~6]{gentile}.

\paragraph{One positive point.}
Take all singletons on the positive integers. Put the uniform distribution on the first
$K\ge2$ points, choose the target location $J$ uniformly among them and set $\eta=1/4$. Let
$P_j$ be the law of one noisy example for location $j$. Under a reference law $P_0$ every
true label on the support is zero. Even if the learner knows both the noise probability and
the input distribution, each example contributes at most
\[
 \kl(P_j\Vert P_0)
 =\frac1K\kl\bigl(\mathrm{Ber}(3/4)\Vert\mathrm{Ber}(1/4)\bigr)
 =\frac{\log 3}{2K}
\]
nats on average, since only the label distribution at $j$ changes. More precisely, mutual
information between $J$ and $m$ observations is bounded by the average divergence to
$P_0^{\otimes m}$, equal to $m\log(3)/(2K)$. An extra genuine example adds at most $h(1/K)$
by the entropy bound in \eqref{eq:entropy}. At accuracy $\eps=1/(8K)$, success requires every
prediction on the support to be correct. Reading off the unique positive location, with an
arbitrary default, thus gives
\[
 \Pr\{R(\widehat f)>\eps\}
 \ \ge\ \Pr\{\widehat J\ne J\}
 \ \ge\ 1-\frac{m\log(3)/(2K)+h(1/K)+\log 2}{\log K}
\]
by Fano's inequality. This holds for improper learners as well. Consequently $m=\Omega(K\log
K)$ is necessary at confidence $9/10$.

\paragraph{Comparison with a stated upper bound.}
Theorem~D.3 in the arXiv version of \citet{caro} states a classical noisy-example bound that
would give $O(1/\eps)$ for $d=1$, $\delta=1/10$ and noise upper bound $\eta_b=1/3$. The
example above satisfies the strict noise inequalities in that statement and rules out this
rate in the stated generality. This comparison concerns only classical noisy labels. It does
not address learning from quantum observations.

\end{document}